\pdfoutput=1
\documentclass{article} 
\usepackage{iclr2027_conference,times}

\usepackage{hyperref}
\usepackage{url}
\usepackage{booktabs} 
\usepackage{amsmath} 
\usepackage{amsfonts} 
\usepackage{microtype} 
\usepackage[table]{xcolor} 
\usepackage{graphicx}
\usepackage{caption}
\usepackage{multirow}

\newcommand{\ourmethod}{LoRA Scope}

\title{LoRA Scope: Semantic Change Probing for\\ LoRA Search and Evaluation}

\author{%
\hspace*{-\tabcolsep}\begin{minipage}[t]{\textwidth}\centering
\textbf{Yuanhe Guo}$^{1,2,*}$\quad
\textbf{Yunkai Ji}$^{1,*}$\\[2pt]
\textbf{Ninghao Lu}$^{1}$\quad
\textbf{Liuyang Bai}$^{1}$\quad
\textbf{Haoming Liu}$^{1,2}$\quad
\textbf{Hongyi Wen}$^{1,2}$\\[4pt]
\normalfont
$^{1}$New York University Shanghai \quad $^{2}$New York University \quad
$^{*}$Equal contribution
\end{minipage}\hspace*{-\tabcolsep}%
}

\iclrfinalcopy
\newif\ifpreprint
\preprinttrue 
\begin{document}

\maketitle
\ifpreprint\lhead{Preprint}\fi

\begin{abstract}
The rapid growth of LoRA adapters for text-to-image diffusion models has made them difficult to understand, evaluate, and search beyond thumbnails and accompanying documentation. We introduce \ourmethod, a framework that represents each LoRA by what it changes: the CLIP-space difference between matched base and LoRA-adapted generations. It connects three complementary components via diagnostic prompts and generated images. \emph{LoUPE} (\underline{Lo}RA \underline{U}nderstanding through \underline{P}rompt \underline{E}xploration) constructs adapter-specific diagnostic prompts using LLM-guided exploration and VLM-guided refinement; the LoUPE Score measures the stability, precision, and strength of the induced changes and correlates with human judgments; and \emph{LoCAL} (\underline{Lo}RA \underline{C}LIP \underline{Al}igner) aligns LoRA weight representations with CLIP embeddings of these prompts and LoRA-generated images through learned query adapters, enabling both text- and image-to-LoRA retrieval without query-time diffusion generation. On a large corpus of real-world LoRAs, \ourmethod{} provides interpretable adapter characterization, human-aligned quality assessment, and scalable, metadata-free retrieval directly from LoRA weights.
\end{abstract}

\section{Introduction}

Low-rank adaptation (LoRA) makes it easy to personalize large generative models without retraining all of their parameters \citep{hu2022lora}. In text-to-image diffusion, this has created a rapidly growing ecosystem of community LoRAs for characters, artistic styles, objects, and visual concepts. Yet the infrastructure for using this ecosystem has not kept pace. Users seeking a particular visual effect often browse thumbnails, titles, tags, and short creator descriptions, even though these artifacts are incomplete proxies for adapter behavior. The core question remains under-specified:
\emph{what does this LoRA actually change about generation, and under which prompts does that change reliably appear?}

Existing personalization and retrieval tools do not fully answer this question. Systems such as Stylus retrieve or compose diffusion adapters from textual descriptions and embeddings \citep{luo2024stylus}, so every candidate must be documented, yet documentation in public model repositories is often incomplete \citep{horwitz2025unsupervised,liang2024systematic}. More recent work such as CARLoS characterizes LoRAs through generated-image behavior for retrieval \citep{sarfaty2025carlos}, but must generate images for every adapter it indexes. Even with documentation, supplied examples may not capture an adapter's full behavior, and image-level metrics such as CLIPScore \citep{hessel2021clipscore} and HPSv3 \citep{ma2025hpsv3widespectrumhumanpreference} assess generated images rather than adapters. These gaps motivate behavioral probing starting from available examples and retrieval directly from adapter weights.

Our starting point is intuitive: \textit{a LoRA is best characterized by its intervention}. Given the same prompt and sampling conditions, we compare the image generated by the base model with the image generated by the LoRA-adapted model, and measure their displacement in CLIP image-embedding space \citep{pmlr-v139-radford21a}. While a single displacement captures the adapter's effect under one prompt, a distribution of such \emph{difference vectors} over diagnostic prompts provides a behavior-grounded fingerprint. This representation focuses on the semantic shifts the adapter consistently induces relative to the base model rather than on the generated images themselves.

\begin{figure}[t!]
  \centering
  \includegraphics[width=1\linewidth]{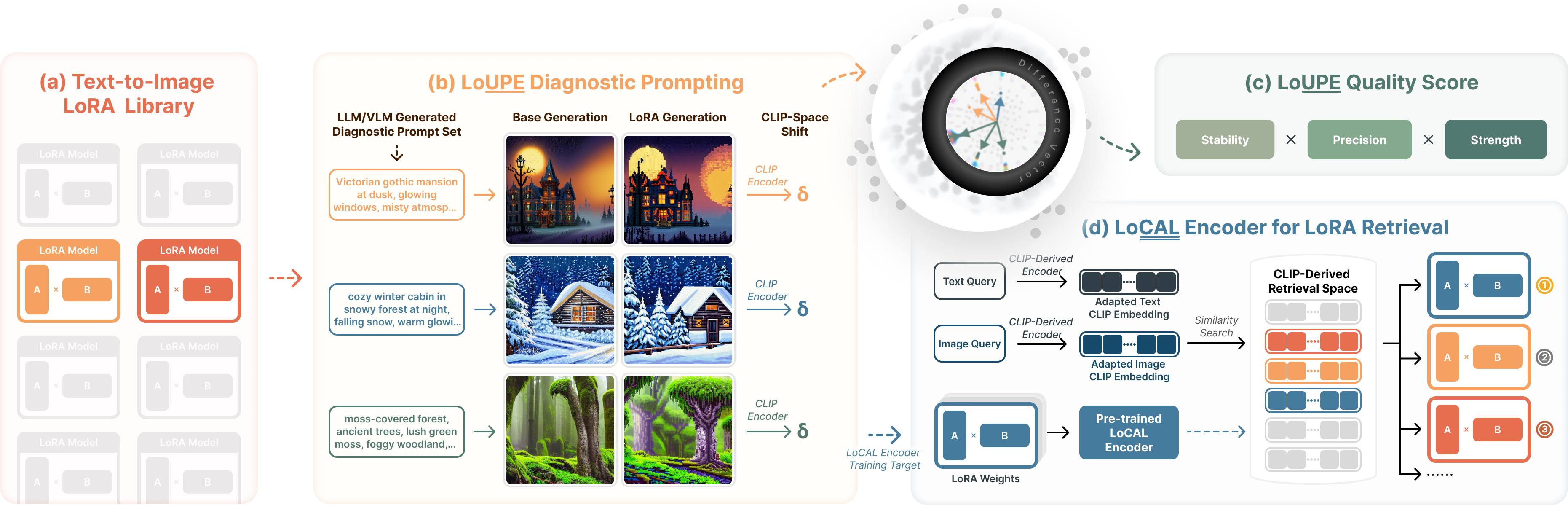}
  \caption{Overview of \ourmethod. LoUPE characterizes LoRAs through CLIP-space semantic changes and yields the LoUPE Score. LoCAL aligns LoRA weight representations with CLIP embeddings of diagnostic prompts and LoRA-generated images via learned query adapters for text and image retrieval.}
  \label{fig:teaser}
\end{figure}

We introduce \ourmethod{} (Fig.~\ref{fig:teaser}), a framework for LoRA characterization, evaluation, and retrieval built around this intervention signal. First, \emph{LoUPE} (\underline{Lo}RA \underline{U}nderstanding through \underline{P}rompt \underline{E}xploration) constructs adapter-specific diagnostic prompt sets: it populates prompts with language-model guidance, generates matched base and LoRA images, and stops when the monitored difference-vector statistics stabilize. A VLM-guided refinement stage then replaces weak prompts with visually grounded prompts that better activate the adapter. Second, the LoUPE Score evaluates adapter quality through the strength, stability, and precision of the induced changes, targeting whether the LoRA has learned a coherent intervention rather than whether individual images score well under generic image-level metrics. Third, \emph{LoCAL} (\underline{Lo}RA \underline{C}LIP \underline{Al}igner) learns a weight-to-CLIP encoder, building on recent weight-space learning methods for LoRAs \citep{putterman2025learningonloras,han2026w2tloraweightsknow}, so text and image queries can retrieve LoRAs from their weights without query-time diffusion generation. These components serve two settings. LoUPE and its score evaluate adapters that come with example prompts, using those examples as the starting point for probing beyond them, while LoCAL is trained once on LoUPE outputs from a documented corpus and then indexes new adapters from their weights alone, without generating new images or relying on accompanying documentation.

We evaluate \ourmethod{} on a large real-world LoRA corpus drawn from the curated ImageGem collection~\citep{guo2025imagegem}. Experiments show that LoUPE constructs stable diagnostic prompt sets, that VLM-guided refinement strengthens weak prompts, and that the LoUPE Score aligns with human adapter-quality judgments better than generic image-level metrics such as CLIPScore \citep{hessel2021clipscore}, aesthetic score \citep{schuhmann2022laion}, and HPSv3 \citep{ma2025hpsv3widespectrumhumanpreference}. For retrieval, LoCAL indexes LoRAs directly from weights and remains competitive with the metadata-based Stylus and Stylus+, especially for image-to-LoRA search, despite using no metadata at inference time.

In summary, our contributions are fourfold: (i) a difference-vector distribution formalism characterizing LoRA behavior in CLIP space; (ii) a two-stage LLM/VLM pipeline for automated, convergence-guided diagnostic prompt-set construction; (iii) a LoRA quality score measuring adapter effectiveness and consistency, validated against human ratings;
and (iv) a contrastive weight-to-CLIP representation learning framework for scalable text- and image-to-LoRA retrieval from real-world weights.

\section{Related Work}

\paragraph{Adapter Selection and Retrieval.}
Language-side adapter-bank work studies supervised reuse, routing, and retrieve-then-compose pipelines for task adapters or LoRA modules \citep{pfeiffer2021adapterfusion,huang2024lorahub,zhao2024loraretriever}. Recent visual systems move closer to open-world diffusion adapters: Stylus retrieves and composes adapters from refined descriptions and prompt keywords \citep{luo2024stylus}, SemLA indexes LoRA libraries with CLIP for test-time domain adaptation \citep{qorbani2025semla}, LoRAverse selects diverse adapter sets with a submodular objective \citep{sonmezer2025loraverse}, and AutoLoRA learns a weight-text retrieval space with gated fusion \citep{li2025autolora}. Closest to our setting, CARLoS builds a metadata-free LoRA descriptor from CLIP differences between base and LoRA-adapted generations for retrieval \citep{sarfaty2025carlos}. Our problem is similarly retrieval-first but targets scalable text- and image-to-LoRA search over community libraries with varying documentation availability, using behavior-grounded diagnostic prompts and a weight-to-CLIP representation learning framework before any downstream composition.

\paragraph{Learning Representations of Model Weights.}
Recent work has shown that fine-tuned checkpoints contain structure beyond their end-task behavior. Model soups average compatible checkpoints \mbox{\citep{pmlr-v162-wortsman22a}}, task arithmetic treats updates as transferable editing vectors \citep{ilharco2023taskarithmetic}, and Git Re-Basin aligns independently trained networks for merging \citep{ainsworth2023gitrebasin}. 
For personalizing diffusion models, weights2weights and ImageGem learn latent spaces over LoRA weights for generation or editing \citep{dravid2024interpreting,guo2025imagegem}. Meta-learning methods generate LoRA or compact adapter weights from image or task conditions (\mbox{\citealp{ruiz2024hyperdreambooth}}; \mbox{\citealp{wu2024difflora}}; \mbox{\citealp{smith2024loradiffusion}}; \mbox{\citealp{jin2024conditionallora}}), while Learning on LoRAs introduces GL-equivariant architectures for low-rank weight spaces \citep{putterman2025learningonloras}. W2T canonicalizes LoRA factors via QR decomposition and SVD, and processes them with a Transformer for attribute classification, performance prediction, and adapter retrieval \citep{han2026w2tloraweightsknow}. In contrast, we target text- and image-to-LoRA search over community diffusion adapters, using diagnostic prompts and generated images to align weight representations with CLIP semantics. 

\paragraph{Cross-Modal Alignment to CLIP Space.}
Shared CLIP-style image-text spaces are a standard substrate for cross-modal retrieval and generative-model scoring \citep{pmlr-v139-radford21a,zhai2022lit}. Several works anchor additional modalities to this space: AudioCLIP adds an audio encoder \citep{guzhov2022audioclip}, MotionCLIP aligns human-motion latents to CLIP text and rendered-image embeddings \citep{tevet2022motionclip}, ULIP aligns point-cloud encoders with image-language representations for 3D understanding \citep{xue2023ulip}, and ImageBind learns a shared embedding across image, text, audio, depth, thermal, and IMU data \citep{girdhar2023imagebind}. Our target differs from these sensory modalities: we align representations of trained LoRA weights with CLIP embeddings of diagnostic prompts and LoRA-generated images through learned query adapters, enabling text and image queries to retrieve reusable LoRA modules without query-time diffusion generation.

\section{Method}

We characterize each LoRA through the semantic change it induces over the base model under diagnostic prompts. Starting from a CLIP-space difference vector, this section builds toward LoUPE prompt construction, LoUPE Score quality estimation, and LoCAL weight-based retrieval.

\subsection{Difference Vector}

Let $\mathcal{G}_{\text{base}}$ and $\mathcal{G}_{\theta}$ denote the base diffusion model and a LoRA-adapted model with weights $\theta$. For a prompt $p$, we sample matched images $x_{\text{base}} = \mathcal{G}_{\text{base}}(p)$ and $x_{\theta} = \mathcal{G}_{\theta}(p)$, and encode them with the CLIP image encoder $\phi_{I}(\cdot) \in \mathbb{R}^{d}$. We measure the LoRA intervention with the image--image difference vector, also used in CARLoS~\citep{sarfaty2025carlos}:

\begin{equation}
  \mathbf{\delta}_{\text{II}}(p;\theta) = \phi_{I}(x_{\theta}) - \phi_{I}(x_{\text{base}}). 
  \label{eq:d_II}
\end{equation}

$\mathbf{\delta}_{\text{II}}$ isolates the adapter's semantic effect by subtracting content attributable to the prompt and the base-model prior; staying within a single modality further ensures this isolation by avoiding the cross-modal offset in CLIP's joint space~\citep{liang2022mind}. Over a prompt set $\mathcal{P}$, the empirical distribution $\{\mathbf{\delta}_{\text{II}}(p;\theta)\}_{p \in \mathcal{P}}$ supports prompt-set convergence and quality scoring. While CARLoS summarizes CLIP-difference vectors from a fixed prompt-and-seed set for retrieval, we use this distribution to construct adapter-specific diagnostic prompts and estimate quality through convergence.

\subsection{LoUPE: Convergence-Guided LoRA Understanding through Prompt Exploration}
\label{sec:loupe}

\begin{figure}[t]
  \centering
  \includegraphics[width=1\textwidth]{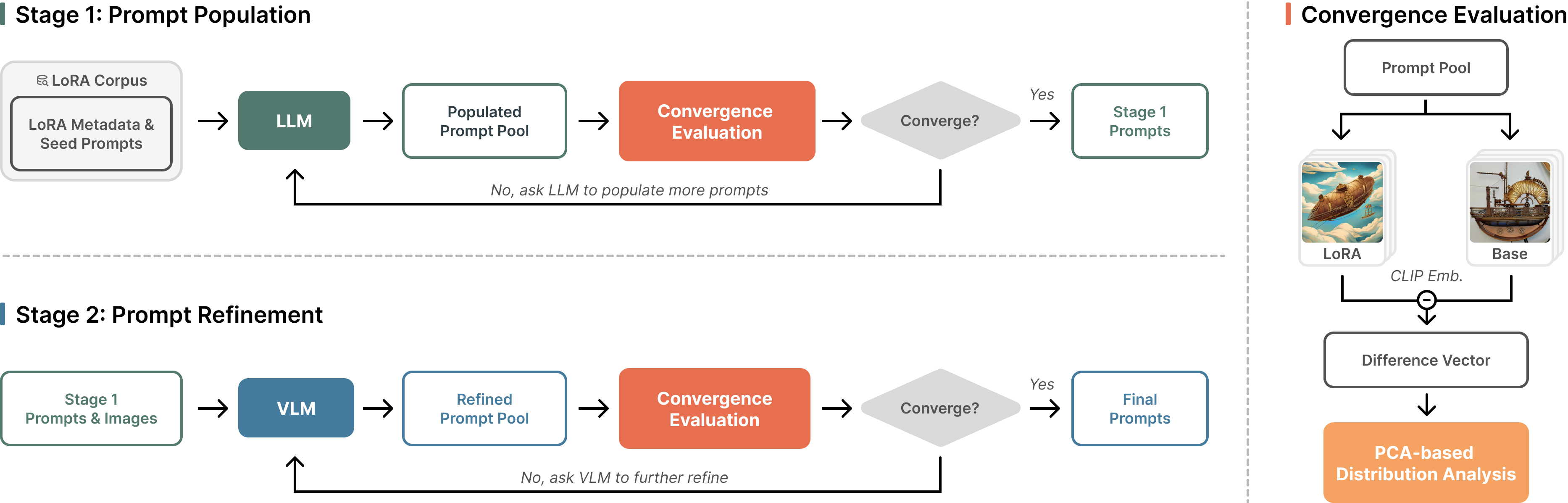}
  \caption{Overview of LoUPE prompt construction. Stage-1 expands metadata and prompts with an LLM until CLIP-space difference statistics stabilize. Stage-2 replaces weak prompts using image-grounded VLM feedback.}
  \label{fig:vlm-method-figure}
\end{figure}

The difference-vector representation depends on the prompt set used to probe a LoRA. Generic prompts may fail to activate a specialized adapter, while supplied examples may cover only part of its behavior. We therefore propose \emph{LoUPE}, an automated pipeline illustrated in Fig.~\ref{fig:vlm-method-figure}. For each LoRA $\theta$, it constructs a diagnostic prompt set $\mathcal{P}^{\star}_{\theta}$ whose mean difference-vector direction and PCA explained-variance curve empirically stabilize.

At iteration $t$, the current prompt pool $\mathcal{P}_{t}$ induces the empirical intervention distribution
\begin{equation}
  \mathcal{D}_{t}(\theta) = \{\delta_{\mathrm{II}}(p;\theta): p \in \mathcal{P}_{t}\} .
\end{equation}

To monitor convergence, we summarize $\mathcal{D}_{t}(\theta)$ by its mean displacement $\boldsymbol{\mu}_{t}$, normalized direction $\bar{d}_{t}$, and cumulative explained-variance curve $c_{t}$:
\begin{equation}
  \boldsymbol{\mu}_{t}(\theta) = \frac{1}{|\mathcal{D}_{t}(\theta)|}\sum_{\delta \in \mathcal{D}_{t}(\theta)}\delta,
  \quad
  \bar{d}_{t}(\theta) = \frac{\boldsymbol{\mu}_{t}(\theta)}{\|\boldsymbol{\mu}_{t}(\theta)\|_{2}},
  \quad
  c_{t}(j) = \frac{\sum_{i=1}^{j}\lambda_{i}}{\sum_{i=1}^{r}\lambda_{i}},\; j=1,\dots,r,
\end{equation}
where $\lambda_{1}\geq \cdots \geq \lambda_{r}$ is the PCA spectrum of the delta matrix at iteration $t$.

We stop prompt expansion when the monitored difference-vector statistics satisfy both criteria
\begin{equation}
  \|c_{t}- c_{t-1}\|_{\infty}< \tau_{\mathrm{var}}, \qquad
  \bar{d}_{t}^{\top}\bar{d}_{t-1}> \tau_{\mathrm{dir}} ,
  \label{eq:convergence}
\end{equation}
corresponding to stability of the PCA spectrum and of the mean LoRA-induced direction. Threshold values are given in Appendix~\ref{app:loupe-prompt-details}.

\paragraph{Stage-1: metadata-guided prompt expansion.}

We initialize $\mathcal{P}_{0}$ from user prompts, trigger words, and metadata tags, then use an LLM to propose additional positive and negative prompt pairs. After each expansion round, we recompute $\mathcal{D}_{t}(\theta)$ and stop when Eq.~(\ref{eq:convergence}) is satisfied.

\paragraph{Stage-2: VLM-guided weak-prompt replacement.}
Some Stage-1 prompts weakly perturb the base generation and contribute little signal. We rank prompts by their CLIP-space activation, replace the lowest-activation prompts using VLM suggestions grounded in LoRA-generated reference images, and retain higher-activation prompts unchanged. The final prompt pool $\mathcal{P}^{\star}_{\theta}$ is used for downstream characterization, quality scoring, and retrieval training. Full prompt-generation templates, activation details, and threshold choices are provided in Appendix~\ref{app:loupe-prompt-details}.

\subsection{LoUPE Score}

A high-quality LoRA should produce a semantic change that is consistent across diagnostic prompts (Stability), concentrated in a compact semantic subspace (Precision), and large enough to be distinguishable from the base model (Strength). We capture these properties with three factors:
\begin{equation}
  \begin{aligned}
    \operatorname{Stability}(\theta) &= s_T(\theta), &
    \operatorname{Precision}(\theta) &= \gamma_T, &
    \operatorname{Strength}(\theta) &=
    \min \left(1, \frac{\|\boldsymbol{\mu}_T(\theta)\|_2}{\eta}\right),
  \end{aligned}
  \label{eq:loupe_score_components}
\end{equation}
where $s_T(\theta)$ is the iteration-penalized directional stability, $\gamma_T = c_T(K)$ is the final top-$K$ PCA coverage, and $\eta$ is the strength saturation threshold. Because Eq.~(\ref{eq:convergence}) bounds changes in $c_t$, $\gamma_T$ is read at a converged value. Full implementation details are given in Appendix~\ref{app:loupe-score-details}.

We combine the three factors multiplicatively:
\begin{equation}
  \operatorname{S_{\mathrm{LoUPE}}}(\theta) = \operatorname{Stability}(\theta) \times \operatorname{Precision}
  (\theta) \times \operatorname{Strength}(\theta). \label{eq:tqs}
\end{equation}
We adopt a multiplicative form so that any single deficient factor drives the overall score toward zero, preventing compensation across components. A high LoUPE Score requires a sufficiently strong intervention that is directionally stable under prompt-set expansion and concentrated in a compact semantic subspace. Conversely, weak adapters, unstable adapters, or adapters with diffuse prompt-specific behavior receive low scores even if they perform well on one individual component.

\subsection{LoCAL: Weight-Based Multimodal LoRA Retrieval}

LoUPE automatically constructs diagnostic prompt sets that expose the semantic effect of a LoRA adapter. We next ask whether this semantic signal can be recovered directly from the adapter weights, so that new LoRAs can be indexed without rerunning the full diagnostic pipeline.

To this end, we propose LoCAL, a weight-based model for multimodal LoRA retrieval. LoCAL maps LoRA weights into a shared retrieval space, supervised by frozen CLIP embeddings of LoUPE diagnostic prompts and their generated images. Learned image and text query adapters map these CLIP features into the same space, enabling both text-to-LoRA and image-to-LoRA retrieval without diffusion-model generation at query time.

\paragraph{LoCAL Encoder Design.}

\begin{figure}[t]
  \centering
  \includegraphics[width=1\textwidth]{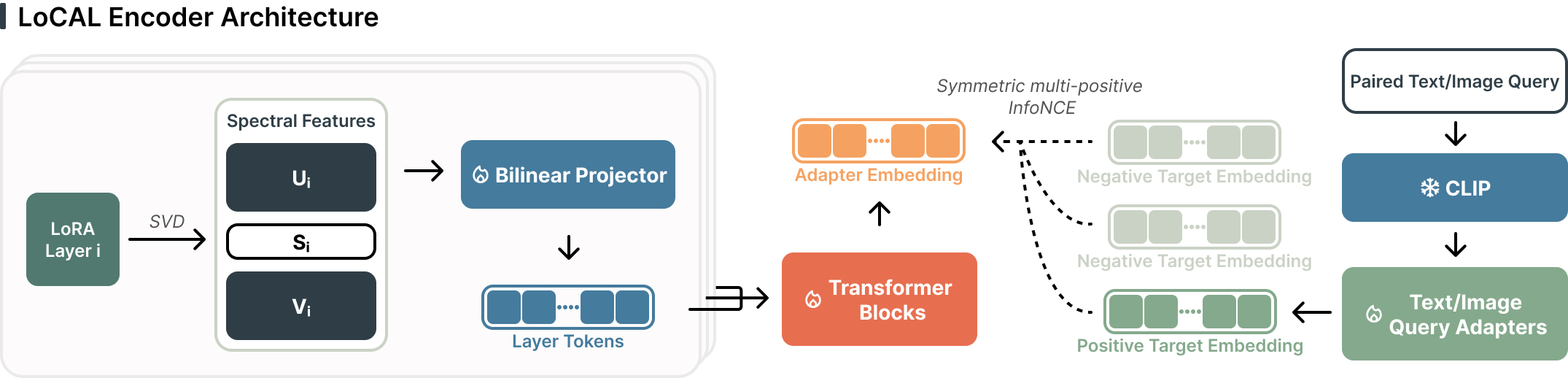}
  \caption{Overview of the LoCAL encoder. Rank-standardized LoRA factors are converted into bilinear spectral features and aggregated by a Transformer into an adapter embedding. Learned image and text query adapters map frozen CLIP features into the shared retrieval space for contrastive alignment.}
  \label{fig:retrieval-method-figure}
\end{figure}

LoCAL builds on the SVD canonicalization and Transformer design of \citet{han2026w2tloraweightsknow}. We replace rank-level Transformer encoding with learned paired bilinear measurements, giving equivalent factorizations of a weight update the same layer representation. A Transformer aggregates these measurements and spectral statistics into a CLIP-dimensional adapter embedding $z$. Separate learned query adapters $g^m$ map frozen CLIP image and text features into this shared space. Fig.~\ref{fig:retrieval-method-figure} summarizes the architecture, with token construction, aggregation, and query-adapter details in Appendix~\ref{app:local-encoder-details}.

\paragraph{Training Objective.}

For each LoRA $a$ in a minibatch $\mathcal B$, we sample paired image and text targets derived from its LoUPE diagnostic prompts and generated images. For modality $m \in \{\mathrm{img},\mathrm{text}\}$, let $\mathcal T_a^m$ index the sampled target occurrences, retaining repetitions as separate entries. Each frozen CLIP feature $c_j$ is mapped to a normalized query embedding $\bar c_j = g^m(c_j)/\lVert g^m(c_j)\rVert_2$. We denote the normalized LoRA embedding by $\hat z_a$, the disjoint union of target indices by $\mathcal T_{\mathcal B}^m = \bigsqcup_{b \in \mathcal B}\mathcal T_b^m$, and the owning LoRA of target $j$ by $a(j)$. We train with a symmetric multi-positive InfoNCE loss, averaging the LoRA-to-target and target-to-LoRA directions for each modality. In the LoRA-to-target direction, we maximize the total probability assigned to the LoRA's sampled positives:
\begin{equation}
  \mathcal L^{m}_{z \rightarrow c}
  =
  -\frac{1}{|\mathcal B|}\sum_{a \in \mathcal B}
  \log
  \frac{\sum_{j \in \mathcal T^m_a} \exp\!\left(\hat z_a^\top \bar c_j / \tau\right)}
       {\sum_{k \in \mathcal T^m_{\mathcal B}} \exp\!\left(\hat z_a^\top \bar c_k / \tau\right)}.
\end{equation}
In the target-to-LoRA direction, each query embedding predicts its owning LoRA:
\begin{equation}
  \mathcal L^{m}_{c \rightarrow z}
  =
  -\frac{1}{|\mathcal T^m_{\mathcal B}|}\sum_{j \in \mathcal T^m_{\mathcal B}}
  \log
  \frac{\exp\!\left(\bar c_j^\top \hat z_{a(j)} / \tau\right)}
       {\sum_{b \in \mathcal B} \exp\!\left(\bar c_j^\top \hat z_b / \tau\right)},
  \qquad
  \mathcal L =
  \frac{1}{4}
  \sum_{m \in \{\mathrm{img},\mathrm{text}\}}
  \left(
  \mathcal L^{m}_{z \rightarrow c}
  +
  \mathcal L^{m}_{c \rightarrow z}
  \right).
\end{equation}
This objective averages both directions across modalities with a learned temperature $\tau$.

\paragraph{Retrieval at Query Time.}
Before retrieval, we encode each LoRA in the corpus once and store its normalized embedding. At query time, we encode the input with the frozen CLIP text or image encoder, apply the corresponding learned query adapter $g^{\mathrm{text}}$ or $g^{\mathrm{img}}$, and normalize the resulting query embedding. We rank LoRAs by cosine similarity to this query embedding in the shared retrieval space. Retrieval therefore requires no diffusion-model generation.

\section{Experiments}

We evaluate LoUPE prompt convergence and refinement, validate LoUPE Score against image-level metrics and human ratings, and test LoCAL text and image retrieval from encoded adapter weights on real-world SD1.5 LoRAs.

\subsection{Experiment Setup}
\label{sec:experiment-setup}

\paragraph{LoRA Corpus.}
We used ImageGem \citep{guo2025imagegem}, which contains community LoRAs, descriptions, user prompts, and generated images. We focus on SD1.5 for tractable preprocessing and representation learning, sampling $6{,}635$ adapters, half by download count for popularity and half uniformly from the remainder for long-tail diversity. The pipeline can extend to other backbones.

\paragraph{Rank Standardization.}
\label{sec:rank-standardization} 

We standardize heterogeneous LoRAs to rank $4$ via randomized SVD for a common LoCAL parameterization. Appendix~\ref{app:rank-standardization} details reconstruction, with negligible approximation error for most adapters.

\paragraph{Data Subsets.} 
We draw subsets from the $6{,}635$-LoRA corpus for each experiment. LoUPE uses all $6{,}635$ adapters for stopping statistics and a fixed cohort of $3{,}965$ for trajectories. Human evaluation uses $140$ adapters. The API budget limited LoCAL preprocessing to $6{,}273$ adapters selected by metadata download counts. We reserve $1{,}254$ for testing and use $5{,}019$ for training and validation. The reported fold of a fivefold split contains $4{,}015$ training and $1{,}004$ validation adapters. LoCAL splits use seed $42$ and are LoRA-disjoint. Selection details accompany each experiment.

\subsection{LoUPE Pipeline Experiments}
\label{sec:loupe_experiments}

We test whether LoUPE in Sec.~\ref{sec:loupe} constructs diagnostic prompts $\mathcal{P}^{\star}_{\theta}$ with rapidly stabilizing Stage-1 difference-vector statistics and stronger, attribute-focused Stage-2 replacements.

\subsubsection{Pipeline Convergence}

\begin{figure}[t]
  \centering
  \includegraphics[width=1\linewidth]{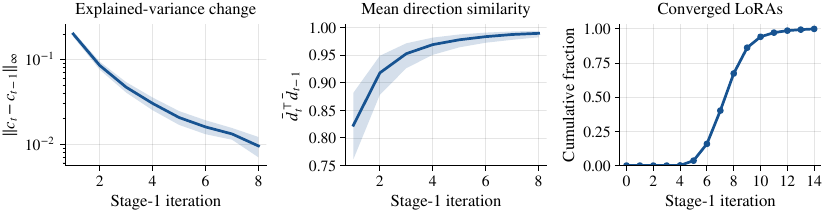}
  \caption{
   Stage-1 prompt expansion stopping statistics. The left panels show medians and interquartile ranges for $3{,}965$ LoRAs remaining in expansion through iteration 8. They track both stopping statistics in Eq.~(\ref{eq:convergence}). The right panel shows the cumulative fraction of all $6{,}635$ LoRAs satisfying Eq.~(\ref{eq:convergence}).
  }

  \label{fig:pipeline-convergence}
\end{figure}

We report population-level stopping statistics and fixed-cohort trajectories separately. Across $6{,}635$ LoRAs, 67.4\% satisfy Eq.~(\ref{eq:convergence}) by iteration 8, 94.2\% by 10, and 100\% by 14, with a median stop of 8 (Fig.~\ref{fig:pipeline-convergence}, right). We track explained-variance curve change and mean direction similarity. The former also bounds the change in top-$K$ coverage $c_t(K)$, which underlies Precision. Because early-stopping adapters leave the pool, trajectories use a fixed cohort of $3{,}965$ adapters that remained in expansion through iteration 8. Thresholds shift where expansion stops, but score rankings remain largely stable: doubling each tolerance moves stopping earlier by up to $2.4$ iterations on average, while LoUPE Scores recomputed at the new stopping points remain highly correlated with the default (Spearman $\rho\geq0.92$; Appendix~\ref{app:threshold-sensitivity}).

We next ask whether the final prompt sets cover how an adapter is actually used. For 92 sampled adapters with enough community prompts, we hold out part of these prompts from LoUPE's inputs and compare prompt sets through their effects $\delta_{\mathrm{II}}$ (Appendix~\ref{app:loupe-coverage}). LoUPE's final sets cover 87\% of the held-out usage, compared with 43\% for an equally sized fixed list from PartiPrompts, and coverage gains flatten near the stopping round. Independent runs on the same adapter recover largely the same effects.

\subsubsection{Effect of VLM-Guided Weak-Prompt Replacement}

Some prompts in the saturated Stage-1 pool weakly perturb the base generation. Stage-2 replaces these weak prompts, identified by activation ($1-\cos$ between base and LoRA image embeddings), with VLM-generated prompts grounded in visible adapter behavior.

Across $6{,}635$ LoRAs and $53{,}817$ matched weak-prompt/replacement pairs, Stage-2 raises mean activation from $0.0849$ to $0.1971$, a gain of $0.1122$ ($2.32\times$). Per-LoRA mean gains are positive for 99.98\% of adapters, with one-sided Wilcoxon signed-rank $p<10^{-300}$. Replacing only weak prompts gives smaller full-pool gains, from $0.1702$ to $0.1833$, with the weakest quartile rising from $0.1010$ to $0.1226$. The open-source Qwen3-VL-30B-A3B-Instruct also yields gains on this step: repeating the first replacement round on 500 LoRAs, all other inputs frozen, gives $+0.137$ versus $+0.118$ for \texttt{gpt-5.2} (Appendix~\ref{app:vlm-choice}).

\subsection{Validating the LoUPE Score}
\label{sec:validating-loupe-score}

The proposed LoUPE Score is designed to measure the quality of a LoRA adapter as an intervention on the base model, rather than the generic quality of the final generated image. This distinction is important because commonly used metrics such as CLIP alignment \citep{hessel2021clipscore}, aesthetic score \citep{schuhmann2022laion}, and HPSv3 \citep{ma2025hpsv3widespectrumhumanpreference} are image-level metrics: they evaluate whether a generated image is aligned, aesthetically pleasing, or preferred by a generic reward model. In contrast, LoUPE Score measures whether the LoRA induces a clear, stable, sufficiently strong, and concentrated change relative to the base model.

We therefore validate LoUPE Score in two steps. First, we compare it with existing image-level metrics to test whether it is redundant with them. Second, we evaluate LoUPE Score using adapter-centric criteria that directly reflect the intended notion of LoRA quality. We additionally include an ablation study of the LoUPE Score components in Appendix~\ref{app:score-component-ablation}.

\subsubsection{Comparison with Existing Image-Level Metrics}
We compare LoUPE Score with commonly used image-level metrics, including CLIP alignment, aesthetic score, and HPSv3. To reduce the confounding effect of prompt difficulty and base-model image quality, we use paired metric improvements rather than raw scores. For each prompt, we compare the image generated with the LoRA adapter against the corresponding reference image generated without the LoRA. For an image-level metric \(m\), we define \(\Delta m = m(x_{\mathrm{LoRA}}) - m(x_{\mathrm{base}})\), where a positive value indicates that applying the LoRA improves that metric.

\begin{figure}[t]
  \centering
  \begin{minipage}[t]{0.46\linewidth}
    \centering
    \includegraphics[width=1.0\linewidth]{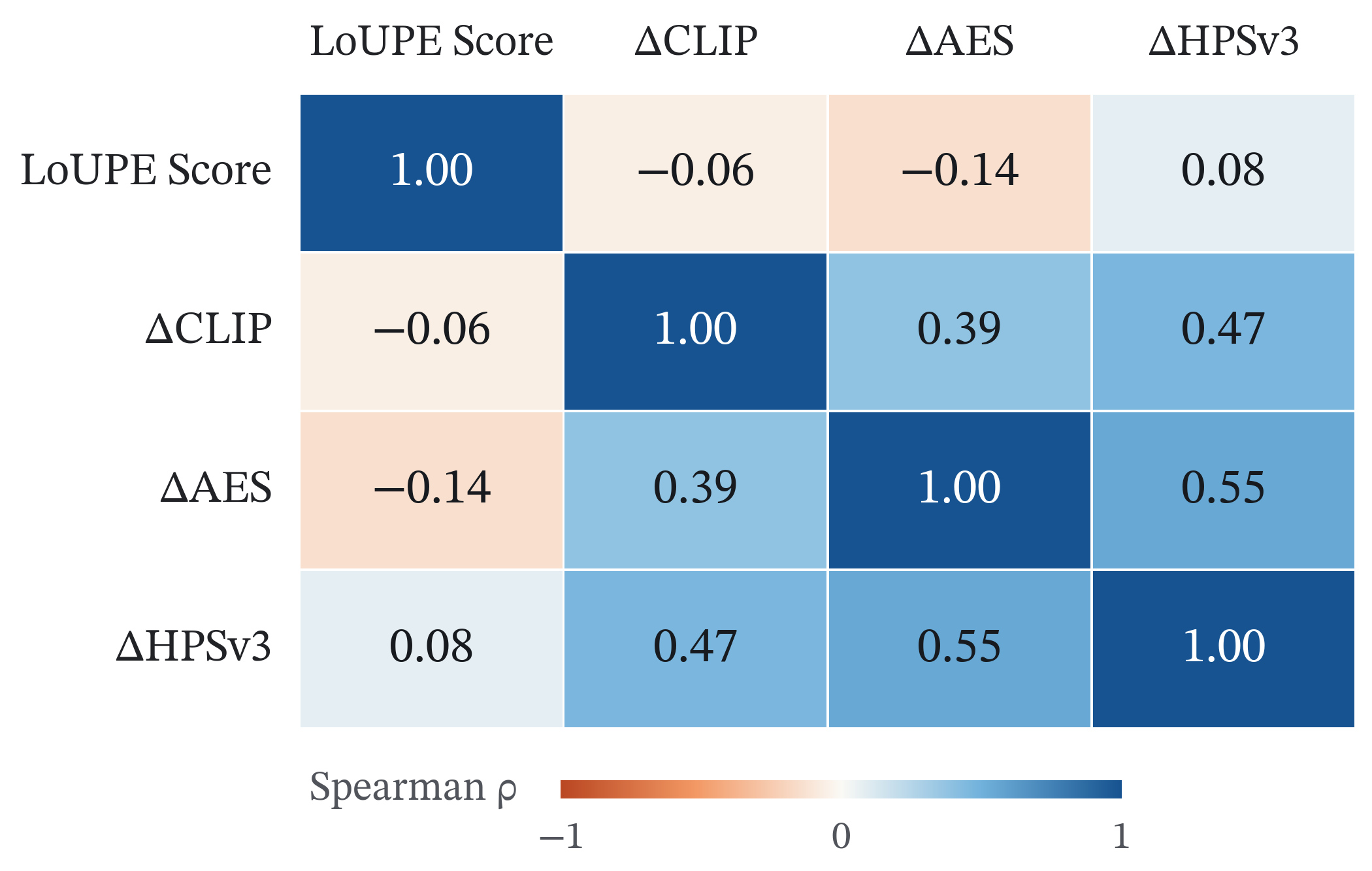}
    \caption{ Spearman correlations with image-level metric gains. LoUPE Score has only small correlation with $\Delta$CLIP, $\Delta$AES, and $\Delta$HPSv3, indicating an orthogonal adapter-level signal. }
    \label{fig:corr-heatmap}
  \end{minipage}
  \hfill
  \begin{minipage}[t]{0.46\linewidth}
    \centering
    \includegraphics[width=1.0\linewidth]{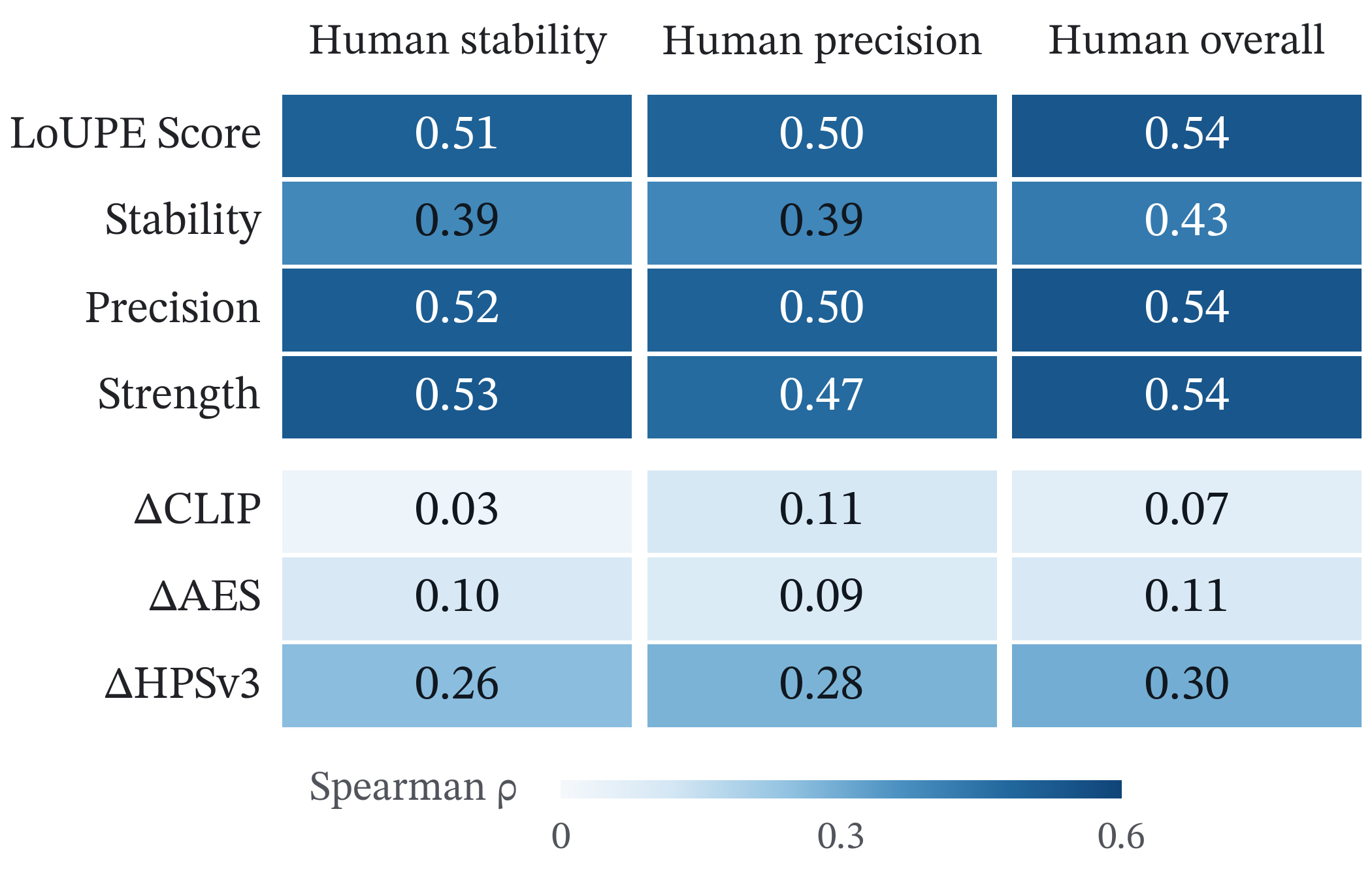}
    \caption{ Spearman correlations with human ratings. LoUPE Score aligns more strongly with human judgments than generic metric gains.  }
    \label{fig:human-corr-heatmap}
  \end{minipage}
\end{figure}

\paragraph{Correlation with Image-Level Metrics.}
Fig.~\ref{fig:corr-heatmap} shows small LoUPE Score correlations with $\Delta$CLIP, $\Delta$AES, and $\Delta$HPSv3 of $\rho=-0.06$, $-0.14$, and $0.08$. Bootstrap 95\% CIs are $[-0.09,-0.03]$, $[-0.17,-0.11]$, and $[0.05,0.11]$ over $n=4{,}519$ adapters. Image-level metrics correlate with one another at $0.39$ to $0.55$, suggesting they are unsuitable proxies for LoRA training quality.

\begin{figure}[t]
  \centering
  \vspace{-4pt}
  \includegraphics[width=0.9\linewidth]{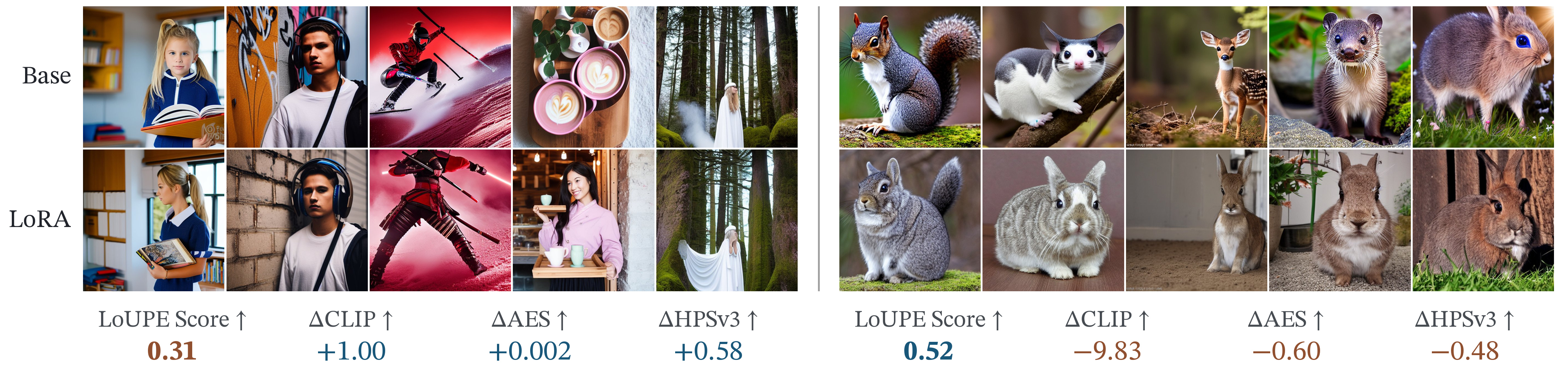}
  \vspace{-4pt}
  \caption{
  Qualitative examples where existing image-level metrics disagree with adapter-level quality. On the left, high image scores accompany weak or inconsistent interventions. On the right, stable, precise effects receive high LoUPE and human scores despite small image-metric gains.
  }
  \label{fig:metric-disagreement-cases}
  \vspace{-4pt}
\end{figure}

\paragraph{Qualitative Results.}
To further illustrate this discrepancy, we present qualitative examples in Fig.~\ref{fig:metric-disagreement-cases}. These examples are selected from LoRAs where LoUPE Score and existing image-level metric improvements disagree. The left example shows that high image-level scores do not necessarily imply a high-quality adapter: the generated image may remain aesthetically pleasing or well aligned with the prompt, while the LoRA-specific effect is weak. The right example shows the opposite behavior: the LoRA intervention is stable and recognizable, but the induced style or subject change is not rewarded by generic image-level metrics. These cases further support the quantitative observation that LoUPE Score measures a distinct adapter-level property rather than generic image
quality.

\subsubsection{Correlation with Human Ratings}

We use $140$ adapters spanning stability and precision, including score extremes, with evaluation-only ratings and instructions in Appendix~\ref{app:Human Rating Design}. The overall human score averages aggregated ratings as $Q_{\mathrm{human}}=(Q_{\mathrm{stability}}^{\mathrm{human}}+Q_{\mathrm{precision}}^{\mathrm{human}})/2$. We report Spearman correlations.

As shown in Fig.~\ref{fig:human-corr-heatmap}, LoUPE Score correlates positively with both human-rated stability and precision, achieving a correlation of $\rho =0.54$ with the human overall score. The correlation is balanced across the two human dimensions: $\rho= 0.51$ for stability and $\rho=0.50$ for precision. This suggests that LoUPE Score captures perceptually meaningful LoRA quality rather than optimizing for only one aspect of the human evaluation.

In contrast, image-level metrics correlate weakly with human LoRA ratings, with $\Delta$CLIP and $\Delta$AES reaching only $\rho=0.07$ and $\rho=0.11$ on the overall score, and $\Delta$HPSv3 reaching $\rho=0.30$. This suggests that generic image-level improvements are poor proxies for adapter-level quality, whereas the LoUPE Score aligns better with human judgments by evaluating the LoRA as an intervention relative to the reference generation.

\subsection{LoRA Retrieval}

We test metadata-free LoRA retrieval from text or image queries using LoCAL's weight embeddings, comparing against Stylus-style baselines indexing creator-provided or generated descriptions and CARLoS using candidate-specific generations.

\paragraph{Stylus-style retrieval baseline.}
We adapt Stylus~\citep{luo2024stylus} Refine-Retrieve with three document variants. \textit{Stylus} uses Civitai titles and descriptions, and \textit{Stylus+} adds tags. \textit{Stylus++} replaces descriptions with \texttt{gpt-5.2}~\citep{openai2025gpt52} descriptions generated from example images and prompts, falling back to original descriptions when unavailable. Stylus++ thus provides an example-informed reference beyond metadata alone. We encode documents with the CLIP text encoder~\citep{pmlr-v139-radford21a} and rank LoRAs by cosine similarity in the shared CLIP space.

\paragraph{CARLoS replication.}
We adapt CARLoS~\citep{sarfaty2025carlos} to SD1.5, retaining its 280 indexing prompts and 280 disjoint retrieval templates but using two rather than sixteen seeds per prompt, giving 560 images per LoRA. We rank candidates by cosine similarity between mean CLIP image- and text-difference vectors. Adapter generations include original trigger words, and strength/consistency filters are disabled to preserve the shared candidate pools.

\paragraph{LoCAL training setup.}
LoCAL uses rank-$4$ unscaled updates $B_iA_i$, excluding the $\alpha/r$ multiplier and text-encoder weights, with $128$ bilinear measurements per layer. We train on the partition in Sec.~\ref{sec:experiment-setup}. Architecture dimensions and training settings appear in Appendices~\ref{app:local-encoder-details} and~\ref{app:local-training-settings}. We also ablate the weight-encoder architecture (Appendix~\ref{app:weight-encoder-ablation}).

\paragraph{Main Retrieval Results.}

\definecolor{bestbg}{HTML}{BFD7EA}
\definecolor{secondbg}{HTML}{E8F1F8}
\newcommand{\best}[1]{\cellcolor{bestbg}\textbf{#1}}
\newcommand{\second}[1]{\cellcolor{secondbg}#1}

\begin{table*}[t]
  \centering
  \caption{
    Image- and text-to-LoRA retrieval performance on ImageGem test sets under increasing candidate-pool sizes.
    We compare LoCAL with Stylus-style baselines that index metadata or generated descriptions, CARLoS, and an Oracle. The methods below each separator build candidate representations from LoRA-generated images or associated prompts. Recall is reported in percent. For the $125$- and $627$-candidate pools, entries are means over five candidate subsets, with standard deviations in Appendix~\ref{app:retrieval-subset-variation}. Dark and light shading mark the highest and second-highest scores within each pool, excluding Oracle.
  }
  \label{tab:main_retrieval}

  \small
  \setlength{\tabcolsep}{4.2pt}
  \begin{tabular}{llccccccccc}
    \toprule
    & & \multicolumn{4}{c}{\textbf{Image-to-LoRA}} & & \multicolumn{4}{c}{\textbf{Text-to-LoRA}} \\
    \cmidrule(lr){3-6} \cmidrule(lr){8-11}
    \textbf{\# LoRAs} & \textbf{Method}
    & R@1$\uparrow$ & R@5$\uparrow$ & R@10$\uparrow$ & MRR$\uparrow$
    & & R@1$\uparrow$ & R@5$\uparrow$ & R@10$\uparrow$ & MRR$\uparrow$ \\
    \midrule

    \multirow{6}{*}{125}
    & Stylus
    & 10.94 & 21.15 & 27.63 & 0.1548
    && 14.36 & 25.17 & 32.32 & 0.1920 \\

    & Stylus+
    & 13.65 & 26.45 & 34.27 & 0.1932
    && 17.05 & 30.76 & 38.89 & 0.2305 \\

    & \textbf{LoCAL}
    & \second{19.61} & \second{42.92} & \best{56.32} & \second{0.3142}
    && 15.35 & 37.57 & 51.56 & 0.2693 \\

    \cmidrule(lr){2-11}

    & CARLoS (2 seeds)
    & \textemdash & \textemdash & \textemdash & \textemdash
    && \second{27.36} & \second{47.68} & \second{57.17} & \second{0.3752} \\

    & Stylus++
    & \best{26.09} & \best{45.36} & \second{55.12} & \best{0.3437}
    && \best{29.81} & \best{50.25} & \best{59.64} & \best{0.3863} \\

    & Oracle
    & 54.95 & 74.56 & 82.61 & 0.6419
    && 72.91 & 87.19 & 91.72 & 0.7941 \\

    \midrule

    \multirow{6}{*}{627}
    & Stylus
    & 5.86 & 11.91 & 15.42 & 0.0850
    && 8.53 & 15.78 & 19.84 & 0.1168 \\

    & Stylus+
    & 7.14 & 14.97 & 19.32 & 0.1054
    && 10.23 & 19.09 & 23.92 & 0.1407 \\

    & \textbf{LoCAL}
    & \second{8.84} & \second{22.22} & \second{30.46} & \second{0.1623}
    && 6.09 & 16.90 & 24.59 & 0.1250 \\

    \cmidrule(lr){2-11}

    & CARLoS (2 seeds)
    & \textemdash & \textemdash & \textemdash & \textemdash
    && \second{15.81} & \second{30.60} & \second{37.84} & \second{0.2338} \\

    & Stylus++
    & \best{15.16} & \best{29.25} & \best{36.10} & \best{0.2124}
    && \best{18.71} & \best{33.94} & \best{41.35} & \best{0.2526} \\

    & Oracle
    & 41.55 & 58.06 & 65.05 & 0.4969
    && 60.65 & 76.07 & 81.35 & 0.6789 \\

    \midrule

    \multirow{6}{*}{1,254}
    & Stylus
    & 4.76 & 9.57 & 12.32 & 0.0686
    && 7.21 & 13.13 & 16.46 & 0.0981 \\

    & Stylus+
    & 5.63 & 11.86 & 15.30 & 0.0832
    && 8.49 & 15.78 & 19.92 & 0.1166 \\

    & \textbf{LoCAL}
    & \second{6.03} & \second{16.21} & \second{22.92} & \second{0.1184}
    && 4.07 & 11.90 & 17.49 & 0.0885 \\

    \cmidrule(lr){2-11}

    & CARLoS (2 seeds)
    & \textemdash & \textemdash & \textemdash & \textemdash
    && \second{12.63} & \second{25.02} & \second{31.57} & \second{0.1907} \\

    & Stylus++
    & \best{11.67} & \best{23.80} & \best{29.71} & \best{0.1691}
    && \best{14.87} & \best{28.22} & \best{35.03} & \best{0.2062} \\

    & Oracle
    & 37.13 & 52.66 & 59.17 & 0.4479
    && 55.65 & 71.19 & 76.57 & 0.6295 \\

    \bottomrule
  \end{tabular}
\end{table*}

We compare LoCAL with replicated baselines on $1{,}254$ unseen LoRAs, using $89{,}852$ unique text queries and $269{,}616$ image queries. Tab.~\ref{tab:main_retrieval} reports Recall@1, Recall@5, Recall@10, and MRR averaged across LoRAs. To study scaling, we evaluate nested pools of $125$, $627$, and $1{,}254$ candidates and restrict queries to the sampled adapters. We use one validation-selected checkpoint throughout and, for the two smaller pools, report means over five randomly sampled subsets. Oracle represents each LoRA by the mean CLIP embedding of its generated prompts for text retrieval and of its generated images for image retrieval.

Retrieval becomes harder for every method as the pool grows. LoCAL's text-to-LoRA Recall@1 stays below Stylus+ at every pool size and also falls below Stylus at $627$ and $1{,}254$ candidates. Stylus++ is the strongest non-Oracle method on nearly every metric and pool size, and CARLoS follows it on text-to-LoRA retrieval. Both build candidate representations from LoRA-generated images, which likely carry richer semantic information than LoCAL can infer from weights. Our input-swap analysis supports this explanation, since Stylus++ depends strongly on aligned example images and paired prompts (Appendix~\ref{app:retrieval-input-swaps}). These LoRA-specific examples may also explain why Stylus++ outperforms CARLoS, whose representations are built from a shared prompt bank.

LoCAL addresses a harder setting. It predicts retrieval semantics from weights alone and uses no candidate metadata or example images at inference. Under this constraint, it remains competitive with Stylus and Stylus+ and outperforms both on every image-to-LoRA metric at every pool size. At $125$ candidates, it also achieves the highest image-to-LoRA Recall@10 among non-Oracle methods. These results indicate that LoCAL learns useful weight-derived semantics for unseen adapters.

In terms of computational cost, LoCAL is far cheaper than CARLoS to index and query. CARLoS reports about seven A6000 GPU-hours per LoRA in its original SDXL setting with 16 seeds~\citep{sarfaty2025carlos}. Our reduced SD1.5 replication with two seeds still takes about five L40S GPU-minutes per LoRA, whereas a trained LoCAL model embeds each LoRA in $16.3$ ms. At query time, LoCAL encodes the text or image once, while CARLoS encodes 280 template-conditioned text pairs.

\section{Discussion}

\paragraph{Findings and implications.}
Informative prompts are essential to adapter evaluation, as specialized LoRAs may appear ineffective when prompts miss their learned behavior. LoUPE's results in Sec.~\ref{sec:loupe_experiments} support adaptive probing, and its final prompt sets are reproducible across runs and cover most held-out community usage (Appendix~\ref{app:loupe-coverage}). Agreement with human-rated stability and precision in Sec.~\ref{sec:validating-loupe-score} supports evaluating reusable modifications alongside image quality. LoCAL separates behavioral training supervision from candidate indexing, retrieving held-out adapters from weights alone in Tab.~\ref{tab:main_retrieval}. This enables search without candidate metadata or example images, complemented by behavioral evaluation.

\paragraph{Limitations.}
We focus on SD1.5 for its large, diverse public adapter corpus, but SDXL and DiT validation remains necessary. Neither component assumes SD1.5-specific structure. LoUPE uses paired base/LoRA generations in a shared embedding space, and LoCAL uses rank-standardized weights. Limited CLIP and VLM semantic coverage may obscure visually salient changes, motivating richer vision encoders. LoUPE's coverage and score rankings also depend on initialization quality (Appendix~\ref{app:loupe-initialization}). LoUPE evaluates consistency over natural usage prompts rather than a controlled factorial design. Free-form prompts reduce assumptions about intended use but cannot isolate modified factors, motivating complementary controlled probing. LoCAL still trails Stylus++ and CARLoS in Recall@1 and pool-size scaling. Both build candidate representations from LoRA-generated images, and our input-swap analysis suggests that this visual information accounts for much of the gap, while encoder capacity and training-set scale may also contribute. Combining weight, metadata, and behavioral signals may help.

\paragraph{Future Work.}
LoRA Scope could extend to adapter composition, conflict detection, automatic library curation, and intervention alignment beyond CLIP. This view may support side-effect auditing, cross-backbone comparisons, and explanations of retrieval relevance and expected changes.

\section{Conclusion}

We introduced \ourmethod, a framework for understanding, evaluating, and retrieving text-to-image LoRA adapters through their semantic interventions. To answer what a LoRA changes in generation and when that change reliably appears, we characterize adapters with CLIP-space difference vectors from matched base and LoRA outputs. LoUPE constructs adapter-specific diagnostic prompts, the LoUPE Score evaluates LoRA-level quality from the induced intervention, and LoCAL recovers a searchable semantic representation directly from LoRA weights. Together, these components show that LoRAs can be indexed and assessed by the visual changes they consistently produce.

\subsection*{Ethics statement}

\ourmethod{} can make large public LoRA libraries easier to search and evaluate, which may reduce trial-and-error costs for creative use. At the same time, improved adapter discovery could also make harmful, copyrighted, or identity-misusing adapters easier to find, so deployment should be paired with dataset filtering, provenance tracking, and policy-aware moderation.

\subsection*{Acknowledgments}
This work is supported by the NYU Shanghai Center for Data Science. This work is also supported in part through the NYU IT High Performance Computing resources, services, and staff expertise.

\clearpage
\bibliography{iclr2027_conference}
\bibliographystyle{iclr2027_conference}

\newpage
\appendix

\section*{Appendix Outline}
\begin{itemize}
  \item \textbf{Appendix A} (\ref{app:rank-standardization}): LoRA rank standardization procedure and reconstruction error.
  \item \textbf{Appendix B} (\ref{app:loupe-prompt-details}, \ref{app:representation-analysis}, \ref{app:pi-ii-convergence}, \ref{app:threshold-sensitivity}, \ref{app:vlm-choice}, \ref{app:metadata-information}, \ref{app:loupe-coverage}, \ref{app:loupe-initialization}): LoUPE prompt construction, post-hoc representation analysis for LoRA identity clustering, empirical justification for the convergence signal choice, a threshold-sensitivity replay of the stopping rule, an open-source VLM replication of Stage-2, metadata information studies, reproducibility and held-out coverage tests, and an initialization ablation.
  \item \textbf{Appendix C} (\ref{app:loupe-score-details}, \ref{app:score-component-ablation}, \ref{app:Human Rating Design}): Full definitions of the stability, precision, and strength score components, a qualitative ablation on distinct failure modes, and the human rating protocol.
  \item \textbf{Appendix D} (\ref{app:local-encoder-details}, \ref{app:local-training-settings}, \ref{app:retrieval-subset-variation}, \ref{app:retrieval-input-swaps}, \ref{app:weight-encoder-ablation}): LoCAL encoder architecture, learned image/text query adapters, sampling and optimization settings, retrieval variation across candidate subsets, controlled retrieval input swaps, and a weight-encoder ablation.
\end{itemize}

\section{Rank Standardization Details}
\label{app:rank-standardization}

\begin{figure}[htbp]
  \centering
  \includegraphics[width=0.45\textwidth]{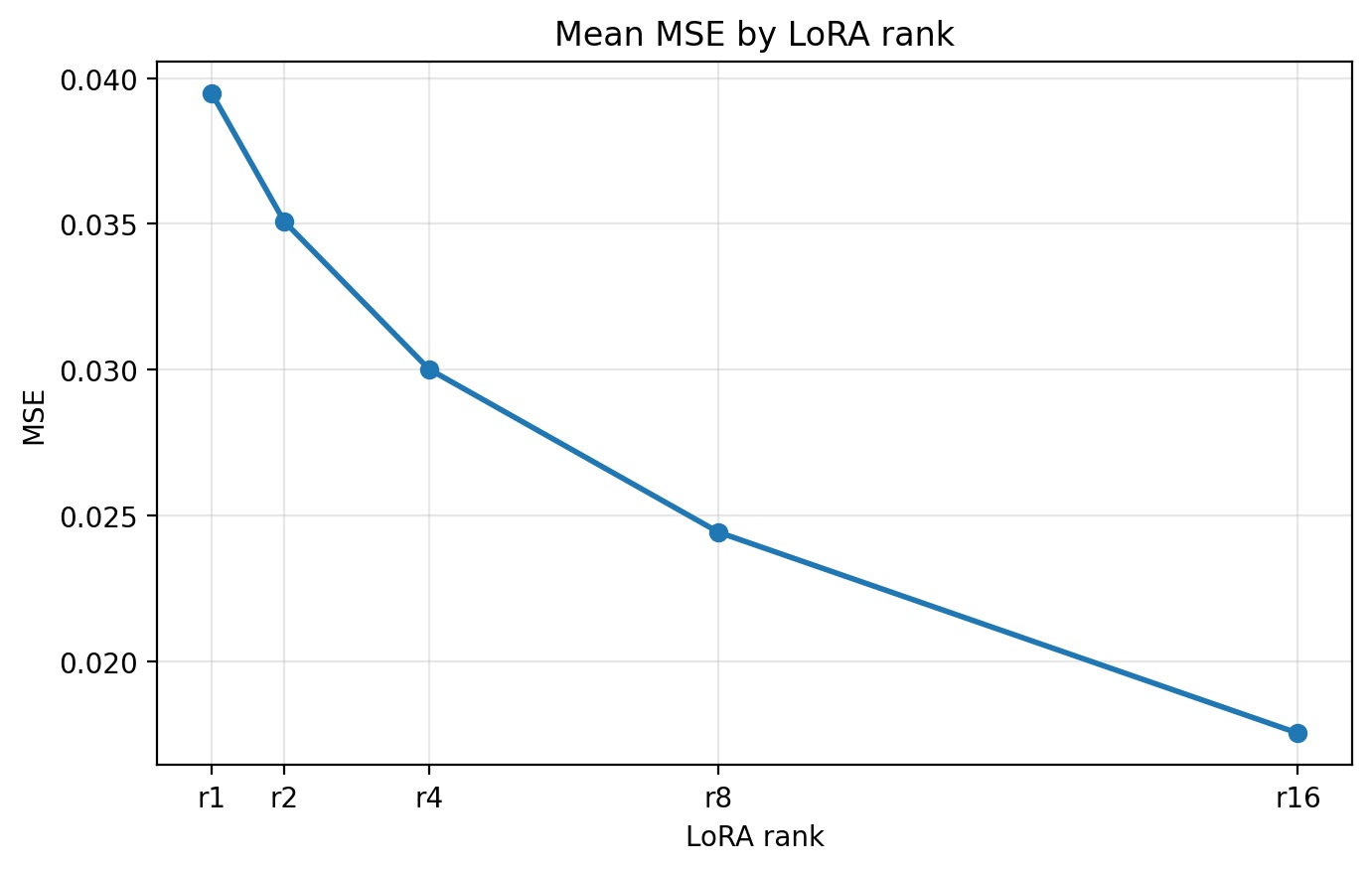}
  \caption{Reconstruction error of LoRA rank standardization. We report the MSE between the original update $\Delta W$ and its randomized-SVD approximation at different target ranks.}
  \label{fig:lora-preproc-mse}
\end{figure}

For each \texttt{lora\_down} and \texttt{lora\_up} pair, we reconstruct the update matrix $\Delta W = W_{\mathrm{up}}W_{\mathrm{down}}$ and compute an approximate randomized SVD with query rank set to the original LoRA rank. Let $U_{r'}$, $S_{r'}$, and $V_{r'}^{\top}$ denote the top $r'$ retained components. We split the singular values symmetrically:
\begin{equation}
  W'_{\mathrm{up}}= U_{r'}S_{r'}^{1/2}, \qquad W'_{\mathrm{down}}= S_{r'}^{1/2}
  V_{r'}^{\top}.
\end{equation}
This yields a fixed-rank adapter with the same layer structure. Fig.~\ref{fig:lora-preproc-mse} shows the average reconstruction error across target ranks. We use $r'=4$ in all subsequent experiments as a balance between approximation quality and efficiency. This post-hoc compression workflow independently arrives at a similar procedure to the concurrent LoRA-Squeeze method of \citet{vulic2026lorasqueeze}, which also reconstructs LoRA updates and applies randomized SVD to obtain lower-rank adapters.

\newpage
\section{LoUPE Details}

\subsection{Prompt Construction}
\label{app:loupe-prompt-details}

\paragraph{Metadata-guided expansion.}
For each LoRA, we initialize $\mathcal{P}_{0}$ from real user prompts associated with the adapter, available trigger words, and metadata tags. The LLM generates additional positive and negative prompt pairs that preserve the observed subject, style, and composition patterns while remaining distinct from the seed examples. When trigger words are available, each generated positive prompt must include at least one trigger word. After each expansion round, we render matched base and LoRA-adapted images, recompute $\mathcal{D}_{t}(\theta)$, and apply the convergence test in Eq.~(\ref{eq:convergence}).

\paragraph{Weak-prompt replacement.}
Stage-1 can produce prompts that only weakly activate the adapter. We measure prompt activation by the CLIP-space image difference
\begin{equation}
  A(p;\theta)=1-\cos(\phi_I(x_{\mathrm{base}}), \phi_I(x_\theta)),
  \label{eq:prompt_activation}
\end{equation}
where higher activation indicates that the prompt exposes a stronger LoRA-specific intervention relative to the base model. We rank Stage-1 prompts by $A(p;\theta)$ and select the lowest-activation prompts as replacement candidates. A VLM receives a small set of LoRA-generated reference images and the weak prompts, then proposes attribute-focused replacements grounded in the visible LoRA behavior. These replacements substitute for the weak prompts in $\mathcal{P}^{\star}_{\theta}$, while higher-activation Stage-1 prompts are retained unchanged. Stage-2 runs up to three replacement rounds; after each round the convergence test of Eq.~(\ref{eq:convergence}) is re-evaluated on the refined pool, and replacement stops early once it is satisfied.

\paragraph{Convergence thresholds.}
The convergence thresholds $\tau_{\mathrm{var}}$ and $\tau_{\mathrm{dir}}$ control the stability criteria for the PCA spectrum and the mean intervention direction. In all pipeline experiments, we use $\tau_{\mathrm{var}}=0.01$ for the explained-variance curve delta and $\tau_{\mathrm{dir}}=0.98$ for mean-direction cosine stability; the thresholds are fixed across LoRAs. Because the number of PCA components can differ between iterations, curves of different length are compared after padding the shorter one with its final value. Our implementation additionally evaluates $|c_{t}(K)-c_{t-1}(K)|<\tau_{\mathrm{gain}}$ with $\tau_{\mathrm{gain}}=\tau_{\mathrm{var}}$; since $|c_{t}(K)-c_{t-1}(K)|\le\|c_{t}-c_{t-1}\|_{\infty}$, this check is implied by the spectrum criterion and never alters a stopping decision. The prompt pool is constructed to stabilize the monitored difference-vector statistics rather than to optimize linguistic diversity alone.

\paragraph{LLM/VLM configuration.}
For the pipeline experiments, the Stage-1 LLM prompt-expansion component uses the OpenAI \texttt{o4-mini} model, and the Stage-2 VLM weak-prompt replacement component uses \texttt{gpt-5.2}. Appendix~\ref{app:vlm-choice} repeats Stage-2 replacement with an open-source VLM.

\subsection{Post-Hoc Representation Analysis}
\label{app:representation-analysis}

After LoUPE produces matched prompt--image pairs, we analyze which CLIP-space
representations preserve semantic LoRA identity.

We use the converged LoUPE outputs from the pipeline run. From the
pipeline manifest, we randomly sample 100 SD1.5 LoRAs with seed 42. For each
LoRA, we group the matched outputs by prompt, sample up to 32 unique prompts and keep up to four generated variations per selected prompt. This gives
12,800 matched examples in total, where each example contains the prompt $p$,
the base-model image $x_{\mathrm{base}}$, and the LoRA-adapted image
$x_{\theta}$ for the same prompt and variation.

We embed prompts and images with CLIP ViT-L/14 and compare six representations:
the LoRA image embedding $\phi_I(x_{\theta})$, the base image embedding
$\phi_I(x_{\mathrm{base}})$, the prompt embedding $\phi_T(p)$, the
prompt--image residual
$\delta_{\mathrm{PI}}=\phi_I(x_{\theta})-\phi_T(p)$, the base--prompt residual
$\phi_I(x_{\mathrm{base}})-\phi_T(p)$, and the intervention residual
$\delta_{\mathrm{II}}=\phi_I(x_{\theta})-\phi_I(x_{\mathrm{base}})$. All
residual features are L2-normalized before clustering. We fit KMeans with
$k=100$ clusters and evaluate agreement with LoRA identity using NMI and ARI.
We also report silhouette score using the ground-truth LoRA identities.

\begin{figure}[htbp]
  \centering
  \includegraphics[width=\linewidth]{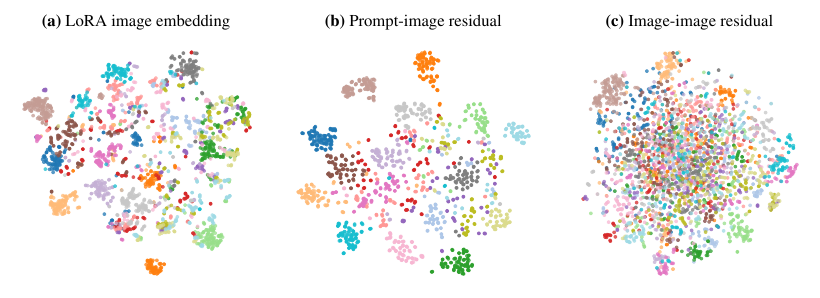}
  \caption{t-SNE projections for a random 20-LoRA subset from the 100-LoRA
    balanced run. \textbf{(a)} LoRA image embedding $\phi_I(x_\theta)$.
    \textbf{(b)} Prompt--image residual
    $\delta_{\mathrm{PI}}=\phi_I(x_\theta)-\phi_T(p)$.
    \textbf{(c)} Image--image residual
    $\delta_{\mathrm{II}}=\phi_I(x_\theta)-\phi_I(x_{\mathrm{base}})$.
    Each color represents one LoRA identity. The quantitative clustering metrics
    in Tab.~\ref{tab:diff-vec-clustering} are computed on the full 100-LoRA
    set.}
  \label{fig:diff-vec-tsne}
\end{figure}

Tab.~\ref{tab:diff-vec-clustering} shows that
$\delta_{\mathrm{PI}}$ gives the strongest cluster-label agreement among the
tested representations, with NMI $0.634$ and ARI $0.337$. Prompt embeddings are
also competitive, which is expected because the LoUPE prompt set is
adapter-specific and often contains LoRA-relevant trigger concepts. In contrast,
$\delta_{\mathrm{II}}$ is much weaker for post-hoc semantic clustering, despite
being the intervention-grounded signal used by the main method.
Fig.~\ref{fig:diff-vec-tsne} visualizes this contrast with t-SNE projections of
a 20-LoRA subset.

\begin{table}[htbp]
  \centering
  \small
  \caption{Representation comparison for LoRA identity clustering on the
    balanced 100-LoRA LoUPE output set. Silhouette is computed using ground-truth
    LoRA identities; NMI and ARI compare KMeans assignments with LoRA identity.
    $\delta_{\mathrm{PI}}$ gives the best cluster-label agreement.}
  \label{tab:diff-vec-clustering}
  \begin{tabular}{@{}lccc@{}}
    \toprule
    \textbf{Representation}                                             & \textbf{Sil. $\uparrow$} & \textbf{NMI $\uparrow$} & \textbf{ARI $\uparrow$} \\
    \midrule
    $\phi_I(x_{\theta})$                                                & 0.010                    & 0.527                   & 0.243                   \\
    $\phi_I(x_{\mathrm{base}})$                                         & -0.018                   & 0.427                   & 0.134                   \\
    $\phi_T(p)$                                                         & \textbf{0.076}           & 0.613                   & 0.320                   \\
    $\delta_{\mathrm{PI}}=\phi_I(x_{\theta})-\phi_T(p)$                 & 0.041                    & \textbf{0.634}          & \textbf{0.337}          \\
    $\phi_I(x_{\mathrm{base}})-\phi_T(p)$                               & 0.033                    & 0.589                   & 0.287                   \\
    $\delta_{\mathrm{II}}=\phi_I(x_{\theta})-\phi_I(x_{\mathrm{base}})$ & -0.008                   & 0.267                   & 0.061                   \\
    \bottomrule
  \end{tabular}
\end{table}

These results support using the prompt--image residual as a descriptive
post-hoc representation of LoRA identity. Subtracting the prompt embedding
emphasizes visual content present in the LoRA output beyond the text prompt.
By contrast, $\delta_{\mathrm{II}}$ isolates the adapter's intervention relative
to the base model, making it appropriate for LoUPE's behavior-grounded
convergence signal but less effective as a standalone semantic clustering
embedding.

\subsection{Choice of Difference Vector for Prompt-Set Convergence}
  \label{app:pi-ii-convergence}

  LoUPE uses the image--image intervention residual
  $\delta_{\mathrm{II}}=\phi_I(x_\theta)-\phi_I(x_{\mathrm{base}})$ as the
  prompt-set convergence signal. We compare this choice against the
  prompt--image residual
  $\delta_{\mathrm{PI}}=\phi_I(x_\theta)-\phi_T(p)$ on a random sample of 100 LoRAs from the $6{,}635$ LoRA corpus (seed 42). The experiment uses the same
  LLM-only Stage-1 prompt-expansion phase, CLIP ViT-L/14 embeddings, and
  top-$K$ PCA coverage statistic with $K=16$. We evaluate both residuals under
  the LoUPE stopping thresholds specified above
  ($\tau_{\mathrm{var}}=0.01$, $\tau_{\mathrm{dir}}=0.98$).

  At the final paired iteration for each adapter, $\delta_{\mathrm{PI}}$ has
  higher top-$K$ PCA coverage than $\delta_{\mathrm{II}}$ ($0.4998$ vs.
  $0.3868$) and slightly higher mean-direction cosine similarity ($0.9990$ vs.
  $0.9909$), while its explained-variance curve change is larger ($0.0182$ vs.
  $0.0073$). These statistics of $\delta_{\mathrm{PI}}$ depend little on the
  adapter. When we replace the LoRA image with the base-model image for the same
  prompt, which gives $\phi_I(x_{\mathrm{base}})-\phi_T(p)$, coverage is
  $0.4909$, curve change is $0.0183$, and direction similarity is $0.9990$. The
  two versions are also strongly correlated across adapters on all three
  statistics (Pearson $r\geq0.90$).

  The convergence statistics of $\delta_{\mathrm{PI}}$ therefore reflect the
  prompt set far more than the adapter. We use
  $\delta_{\mathrm{II}}$ as LoUPE's convergence control signal because it more directly
  isolates the LoRA intervention relative to the base model and converges
  reliably across the sampled adapters. In contrast, $\delta_{\mathrm{PI}}$
  remains useful for post-hoc semantic clustering, where retaining
  prompt-related semantic identity can be beneficial.

\subsection{Convergence Threshold Sensitivity}
\label{app:threshold-sensitivity}

The convergence thresholds determine only where Stage-1 expansion stops; they do not alter the prompts proposed before that point. We therefore replay the two-criterion stopping rule of Eq.~(\ref{eq:convergence}) on the saved per-iteration statistics of all $6{,}635$ LoRAs under perturbed thresholds. For $\tau_{\mathrm{dir}}$ we scale the tolerance $1-\tau_{\mathrm{dir}}$, since scaling the cosine itself is meaningless. Because the saved histories end at the default stopping iteration, looser variants are fully observable (they can only stop earlier), whereas tighter variants are right-censored: for these we report only the fraction of LoRAs whose default stopping iteration already satisfies the tighter rule. The replay perturbs only the Stage-1 stopping decision; in the pipeline the same criteria also terminate Stage-2 replacement rounds, which the replay does not reproduce.

Stage-1 stopping directly determines the statistics that enter the LoUPE Score, so at each variant's stopping iteration $T'$ we recompute Stability and Precision from the Stage-1 statistics at $T'$ following Appendix~\ref{app:loupe-score-details}, with the iteration penalty applied to $T'$; Strength is held at its stored converged value because per-iteration mean norms are not logged. The scores reported in Sec.~\ref{sec:validating-loupe-score} are computed after Stage-2 replacement, which we do not re-run here. Stage-2 changes these inputs little: over the $4{,}519$ scored adapters in the default runs, replacement shifts Precision by a median of $0.0035$ and the raw stability cosine by $0.0027$. The score recomputed from the Stage-1 end statistics correlates with the reported score at Spearman $\rho=0.958$ with the penalty applied at the Stage-1 stop and at $\rho=0.995$ when the penalty is evaluated at the same final iteration, so the remaining difference stems from the penalty's iteration count rather than from Stage-2 changes to the statistics. Variant and default are always compared under identical computation.

\begin{table}[h]
  \centering
  \small
  \caption{Replay of the Stage-1 stopping rule under perturbed thresholds ($n=6{,}635$). Stop unchanged: fraction of LoRAs with the same stopping iteration as the default. Shift: mean number of iterations by which stopping moves earlier. Jaccard: mean prompt-pool overlap with the default pool. $\rho$ and top-$10\%$: Spearman correlation and top-decile overlap of LoUPE Score rankings, recomputed from Stage-1 statistics, against the default.}
  \label{tab:threshold-sensitivity}
  \begin{tabular}{lccccccc}
    \toprule
    Variant & $\tau_{\mathrm{var}}$ & $\tau_{\mathrm{dir}}$ & Stop unchanged & Shift & Median stop & Jaccard & $\rho$ / top-$10\%$ \\
    \midrule
    Default & 0.01 & 0.98 & -- & -- & 8 & -- & -- \\
    $\tau_{\mathrm{var}}\times 2$ & 0.02 & 0.98 & 23.5\% & 1.68 & 6 & 0.817 & 0.940 / 78.6\% \\
    $(1-\tau_{\mathrm{dir}})\times 2$ & 0.01 & 0.96 & 83.7\% & 0.35 & 8 & 0.968 & 0.985 / 98.6\% \\
    Both $\times 2$ & 0.02 & 0.96 & 8.5\% & 2.40 & 5 & 0.746 & 0.925 / 77.7\% \\
    \midrule
    $\tau_{\mathrm{var}}/2$ & 0.005 & 0.98 & 17.5\% & \multicolumn{4}{c}{right-censored} \\
    $(1-\tau_{\mathrm{dir}})/2$ & 0.01 & 0.99 & 56.7\% & \multicolumn{4}{c}{right-censored} \\
    Both $/2$ & 0.005 & 0.99 & 9.5\% & \multicolumn{4}{c}{right-censored} \\
    \bottomrule
  \end{tabular}
\end{table}

Tab.~\ref{tab:threshold-sensitivity} shows that loosening $\tau_{\mathrm{var}}$ moves most stopping points earlier and reduces prompt-pool overlap, so the stopping iteration itself is sensitive to this threshold. The score ranking is not: its Spearman correlation with the default stays at or above $0.92$ under every loosened variant, and the top decile is at least $77\%$ preserved. We do not extrapolate beyond the observed trajectories for the tighter variants. All replays use SD1.5 rank-4 adapters; other backbones or ranks may stop at different iterations and could require retuned tolerances, which would test the portability of the stopping parameters rather than the robustness of the rankings reported here.

\subsection{Stage-2 Replacement with an Open-Source VLM}
\label{app:vlm-choice}

To test whether Stage-2 depends on the closed-source \texttt{gpt-5.2}, we repeat the first replacement round with the open-source Qwen3-VL-30B-A3B-Instruct on a random sample of 500 LoRAs (seed 42) from the corpus. Everything except the VLM is frozen to the original run: the Stage-1 prompt pool and its activation ranking, the four context images shown to the VLM, the four weak prompts selected for replacement, the decoding temperature ($0.4$), and the rendering configuration (SD1.5, 20 denoising steps, guidance $7.5$, four seeds per prompt, CLIP ViT-L/14 embeddings). This yields $2{,}000$ matched weak-prompt/replacement pairs per VLM. The VLM only proposes candidates; whether a candidate is retained is decided by its measured activation after rendering, and the pool is re-ranked after each round, so a weak replacement can itself be replaced later. Because this experiment evaluates first-round proposals before any later correction, it measures proposal failures directly.

\begin{table}[h]
  \centering
  \small
  \caption{Stage-2 weak-prompt replacement with two VLMs on the same 500 LoRAs ($2{,}000$ pairs each). Gains are paired differences in activation $A(p;\theta)$ relative to the replaced weak prompt; intervals are paired LoRA-level bootstrap 95\% CIs ($10{,}000$ resamples).}
  \label{tab:vlm-choice}
  \begin{tabular}{lccc}
    \toprule
    & Weak prompts & \texttt{gpt-5.2} & Qwen3-VL-30B-A3B \\
    \midrule
    Mean activation & 0.075 & 0.193 & 0.212 \\
    Mean gain over weak prompts & -- & $+0.118$ $[0.114, 0.122]$ & $+0.137$ $[0.132, 0.142]$ \\
    Pairs with positive gain & -- & 97.5\% & 98.6\% \\
    LoRAs with positive mean gain & -- & 100\% & 99.4\% \\
    \bottomrule
  \end{tabular}
\end{table}

Both VLMs reproduce the Stage-2 effect (Tab.~\ref{tab:vlm-choice}); the open-source model's gain is slightly larger (Qwen minus \texttt{gpt-5.2}: $+0.019$, 95\% CI $[0.014, 0.024]$). Absolute levels differ from Sec.~\ref{sec:loupe_experiments} because this is a 500-LoRA subsample restricted to the first round. Proposal failures are rare for both models: 51 of $2{,}000$ \texttt{gpt-5.2} replacements and 29 of $2{,}000$ Qwen replacements decrease activation, with mean changes of $-0.015$ and $-0.043$ against $+0.122$ and $+0.139$ for improving replacements. These failing pairs start from higher activation than the weak-prompt average ($0.100$ and $0.165$ versus $0.075$), consistent with less room for improvement.

\subsection{Analysis of Metadata Components}
\label{app:metadata-information}

Surveys of public model repositories report substantial documentation gaps \citep{horwitz2025unsupervised,liang2024systematic}. ImageGem provides a curated corpus with descriptive metadata and example images paired with prompts, supporting behavioral probing and LoCAL training. We analyze the information in these records through three studies of agreement, distinctiveness, and prompt coverage. These studies draw on the $6{,}273$ adapters preprocessed for LoCAL within our $6{,}635$-adapter corpus.

\paragraph{Agreement with uploader examples.}
We compare each LoRA's title or description with its uploader-provided prompts and gallery images using CLIP ViT-B/32. For the control, we retain the descriptive field and substitute examples from 50 randomly selected other LoRAs. Cosine similarities are averaged within each LoRA and then across LoRAs. Table~\ref{tab:metadata-agreement} shows that titles and descriptions agree more closely with their own examples, indicating that these fields provide useful adapter-specific information.

\begin{table}[htbp]
  \centering
  \small
  \caption{Agreement between descriptive fields and uploader examples, measured by mean CLIP ViT-B/32 cosine similarity. The control uses examples from other LoRAs while retaining the original descriptive field.}
  \label{tab:metadata-agreement}
  \begin{tabular}{lcc}
    \toprule
    Comparison & Same LoRA & Other-LoRA control \\
    \midrule
    Title and original prompts & 0.592 & 0.499 \\
    Description and original prompts & 0.652 & 0.583 \\
    Description and original gallery images & 0.263 & 0.220 \\
    \bottomrule
  \end{tabular}
\end{table}

\paragraph{Tag and trigger-phrase distinctiveness.}
We compare normalized tag sets and trigger-phrase sets across LoRA versions. As shown in Table~\ref{tab:metadata-distinctiveness}, tags are frequently shared across versions, while trigger phrases are more distinctive but sparse. These fields provide concise cues about an adapter, motivating further exploration through prompts that elicit its behavior.

\begin{table}[htbp]
  \centering
  \small
  \caption{Distinctiveness and size of normalized tag and trigger-phrase sets across LoRA versions. Exact-set sharing measures overlap rather than semantic equivalence.}
  \label{tab:metadata-distinctiveness}
  \begin{tabular}{lcc}
    \toprule
    Measurement & Tags & Trigger phrases \\
    \midrule
    Versions sharing an identical set with another version & 31.79\% & 6.65\% \\
    Median number per version & 5 & 1 \\
    \bottomrule
  \end{tabular}
\end{table}

\paragraph{Coverage beyond supplied prompts.}
We measure coverage as the percentage of prompts with a counterpart in the other set at CLIP ViT-B/32 cosine similarity of at least $0.6$. For each LoRA, we randomly sample equal numbers of uploader-provided and LoUPE-generated prompts, up to 16 from each set. We repeat sampling 50 times and average coverage first within each LoRA and then across LoRAs. LoUPE prompts cover 82.69\% of uploader prompts, while uploader prompts cover 65.86\% of LoUPE prompts. This asymmetry indicates that LoUPE retains substantial overlap with supplied examples while exploring additional content in prompt embedding space. Appendix~\ref{app:loupe-coverage} complements this analysis by measuring coverage of held-out usage in adapter-effect space.

\subsection{Reproducibility and Coverage of Observed Usage}
\label{app:loupe-coverage}

We evaluate whether LoUPE initialized from informative community prompts yields reproducible exploration and covers held-out usage. Community prompts are available for all $6{,}635$ adapters in our corpus, with a median of 21 distinct prompts per adapter. The additional coverage and initialization experiments use 100 randomly sampled adapters and \texttt{gpt-6-luna} for Stage-1 expansion in place of the original pipeline's \texttt{o4-mini}. Coverage is evaluated on the 92 adapters with at least four distinct community prompts, with a subset held out from every method's inputs.

We compare prompt sets through their adapter-effect vectors in Eq.~(\ref{eq:d_II}). A prompt is covered when its effect lies within a nearest-neighbor radius of an effect in the compared set. Held-out coverage is the fraction of held-out prompts covered by the evaluated set. This measures similarity of adapter-induced changes rather than similarity of prompt text.

We independently run LoUPE twice on each of 30 adapters. Table~\ref{tab:loupe-coverage} compares overlap across runs with overlap between random halves of the same run and between different adapters. Agreement across runs is close to the within-run reference and substantially greater than the between-adapter reference. The mean effect directions across independent runs have cosine similarity $0.925$.

Coverage increases through exploration, with the final round adding only $1.2$ percentage points (Table~\ref{tab:loupe-coverage}). As a fixed reference, we use one list of 100 randomly sampled \href{https://github.com/google-research/parti/blob/main/PartiPrompts.tsv}{PartiPrompts} for every adapter, evaluated without LoUPE. Subsampling this list and LoUPE's final set to equal sizes per adapter, averaging 58 prompts, preserves LoUPE's coverage advantage. Table~\ref{tab:loupe-coverage} distinguishes this matched-count comparison from the full-list result.

\begin{table}[htbp]
  \centering
  \small
  \caption{Prompt-set overlap and held-out usage coverage in adapter-effect space. Overlap compares independent runs on 30 adapters with within-run and between-adapter references. Held-out coverage is evaluated on 92 adapters. The matched-count comparison subsamples both final prompt sets to equal sizes per adapter.}
  \label{tab:loupe-coverage}
  \begin{tabular}{lc}
    \toprule
    Comparison or prompt set & Percentage \\
    \midrule
    \multicolumn{2}{l}{\textit{Prompt-set overlap}} \\
    Independent runs of the same adapter & 84.5\% \\
    Random halves of the same run & 89.0\% \\
    Different adapters & 3\% \\
    \midrule
    \multicolumn{2}{l}{\textit{Coverage of held-out community usage}} \\
    Initial expansion round & 64\% \\
    Halfway through expansion & 81\% \\
    Stopping round & 87\% \\
    Fixed PartiPrompts, full 100-prompt list & 47\% \\
    LoUPE at matched prompt counts & 87\% \\
    Fixed PartiPrompts at matched prompt counts & 43\% \\
    \bottomrule
  \end{tabular}
\end{table}

We also extend the initial eight generated prompts with random PartiPrompts to match each adapter's final prompt count. Averaged over 20 random draws, this baseline covers $70\%$ of held-out usage, below LoUPE. LLM-only expansion at each adapter's LoUPE stopping round reaches the same reported coverage as full LoUPE. VLM refinement increases mean activation from $0.21$ to $0.22$ while preserving that coverage. These comparisons match prompt counts or use LoUPE's adapter-specific stopping rounds and do not establish equal total computation or a comparison with an independently chosen fixed-round budget.

With exploration initialized from informative community prompts, LoUPE's final prompt sets are reproducible across independent runs and cover most held-out community usage, and coverage gains diminish near the stopping point. This supports the stopping rule as an empirical saturation criterion, although it does not establish convergence of the full difference distribution or exhaustive coverage of adapter capabilities.

\subsection{Effect of Initialization}
\label{app:loupe-initialization}

Using the evaluation setup and fixed-prompt reference in Appendix~\ref{app:loupe-coverage}, we compare initialization from community prompts, cold-start initialization, and prompts from another adapter. In the cold-start condition, the LLM generates initial prompts without adapter-specific metadata or examples. Table~\ref{tab:loupe-initialization} reports how initialization changes coverage, stopping, and LoUPE Score rankings.

\begin{table}[htbp]
  \centering
  \small
  \caption{Effect of initialization on LoUPE. Coverage concerns held-out community usage. Stopping iterations are means, and score rank correlations use community-prompt initialization as the reference.}
  \label{tab:loupe-initialization}
  \begin{tabular}{lccc}
    \toprule
    Prompt set & Coverage & \shortstack{Mean stopping\\iteration} & \shortstack{Score rank\\correlation} \\
    \midrule
    LoUPE with community prompts & 0.87 & 7.1 & \textemdash \\
    LoUPE with cold-start initialization & 0.53 & 10.8 & 0.04 \\
    LoUPE with mismatched prompts & 0.56 & 7.8 & $-0.04$ \\
    \bottomrule
  \end{tabular}
\end{table}

Community-prompt initialization achieves the highest coverage and stops earlier than cold-start initialization. Cold-start LoUPE still improves over the fixed prompt list, with a coverage difference of $0.06$ and a 95\% confidence interval of $[0.03,0.10]$. Its VLM replacements also elicit stronger adapter effects than the prompts they replace, with mean activation increasing from $0.03$ to $0.17$. These results show that exploration and refinement remain effective under cold-start initialization, while informative examples guide exploration more effectively toward observed community usage.

Initialization also affects LoUPE Score rankings. An independent run initialized with community prompts has rank correlation $0.73$ with the reference run, while cold-start and mismatched initialization show little agreement with that reference. These results link score rankings to the behaviors explored by each prompt set and support using informative starting examples when evaluating adapters against community usage.

\newpage
\section{LoUPE Score Details}

\subsection{Score Definition}
\label{app:loupe-score-details}

\paragraph{Stability.}
A high-quality LoRA should induce a directionally stable effect: after the diagnostic prompt set has been expanded, adding more prompts should not substantially change the mean intervention direction. We use the cosine similarity between the final mean direction and the previous iteration's mean direction:
\begin{equation}
  \operatorname{Stab}_{\mathrm{raw}}(\theta) = \operatorname{clip}_{[0,1]}\left
  ( \bar{d}_{T}(\theta)^{\top}\bar{d}_{T-1}(\theta) \right), \label{eq:raw_stability}
\end{equation}
where $\operatorname{clip}_{[0,1]}(z)=\min(1,\max(0,z))$. However, an adapter that requires many refinement iterations to stabilize is less reliable as a training artifact than one whose behavior is identified quickly. We therefore apply an iteration penalty:
\begin{equation}
  s_T(\theta) = \operatorname{Stab}_{\mathrm{raw}}(\theta)
  \cdot 2^{ - \frac{ \max(0, T - T_{\mathrm{ref}}) }{ \tau_{\mathrm{iter}}} }.
  \label{eq:stability_penalty}
\end{equation}
In our experiments, we set $T_{\mathrm{ref}}=10$ and $\tau_{\mathrm{iter}}=8$. Thus, no penalty is applied when the final iteration is at or below 10, and every additional 8 iterations halves the stability multiplier.

\paragraph{Precision.}
We define precision as the final top-$K$ PCA coverage:
\begin{equation}
  \operatorname{Precision}(\theta) = \gamma_{T} = c_{T}(K).
\end{equation}
This quantity is the final value of the top-$K$ PCA coverage $c_{t}(K)$ monitored during convergence; its change is bounded by the spectrum criterion in Eq.~(\ref{eq:convergence}), so it has saturated by iteration $T$. We refer to it as precision because it measures how concentrated the adapter's effect is: a precise LoRA produces variations that are largely explained by a small number of dominant directions, whereas a noisy or prompt-dependent LoRA spreads its effect across many unrelated directions. We use $K=16$ throughout our experiments.

\paragraph{Strength.}
Stability and precision alone are insufficient: an adapter may appear stable and low-dimensional simply because it has little measurable effect. We measure the magnitude of the final mean intervention as
\begin{equation}
  \operatorname{strength\_norm}(\theta) = \left\| \boldsymbol{\mu}_{T}(\theta)
  \right\|_{2}. \label{eq:strength_norm}
\end{equation}
To prevent very large magnitudes from dominating the final score, we use a saturating strength factor
\begin{equation}
  \operatorname{Strength}(\theta) = \min \left( 1, \frac{ \operatorname{strength\_norm}(\theta) }{ 0.02
  }\right), \label{eq:strength_factor}
\end{equation}
so $\eta=0.02$ in Eq.~(\ref{eq:loupe_score_components}). This term penalizes adapters whose average effect is too weak to be reliably observed in the embedding space, while assigning full strength credit once the effect reaches the threshold.

\subsection{Score Component Ablation}
\label{app:score-component-ablation}
\begin{figure}[t]
  \centering
  \includegraphics[width=\linewidth]{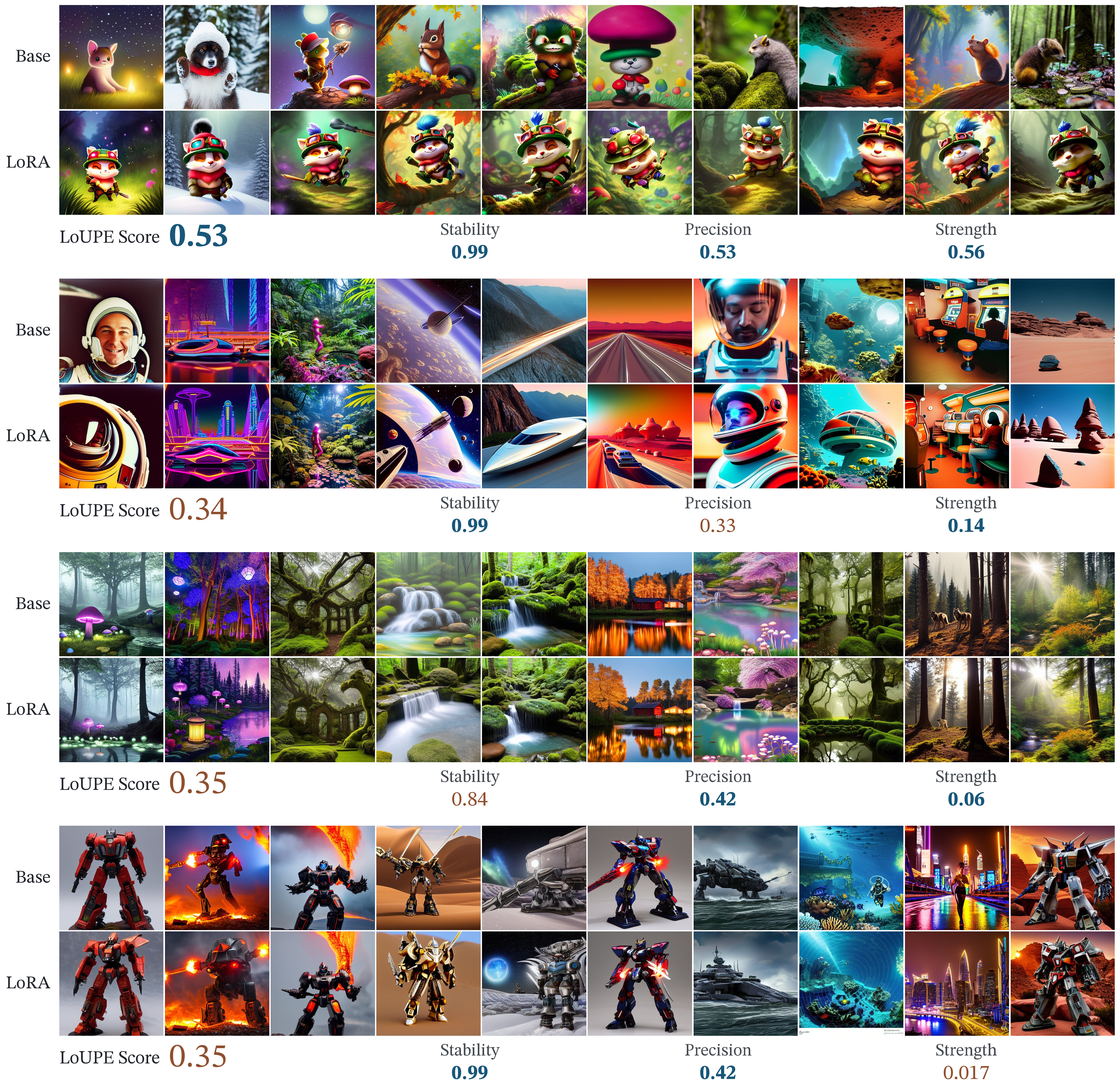}
  \caption{
  Qualitative case study of LoUPE Score components. Here the strength term refers to $\operatorname{strength\_norm}(\theta)$ in Eq.~(\ref{eq:strength_norm}). High-quality adapters require stable, precise, and sufficiently strong interventions. Removing any component can fail to distinguish important failure modes, such as inconsistent effects, imprecise modifications, or overly weak LoRA-induced changes.
  }
  \label{fig:component-case-study}
\end{figure}

Fig.~\ref{fig:component-case-study} shows representative LoRAs selected by their component scores. The high-quality example receives consistently high scores across stability, precision, and strength, and visually exhibits a clear and localized LoRA-induced effect. In contrast, the low-stability example produces the target effect only in some generations, indicating that measuring precision or strength alone is insufficient. The low-precision example introduces a visible change, but the modification is spatially inaccurate or affects irrelevant regions. Finally, the weak-intervention example preserves image quality but induces only a subtle change relative to the base generation.

These cases demonstrate that the three components capture complementary failure modes. Stability measures whether the LoRA effect is consistent, precision measures whether the effect is localized to the intended target, and strength prevents trivial adapters that barely alter the base generation from receiving high scores. Their combination provides a more faithful adapter-level quality measure than any single component alone.

\subsection{Human Rating Design}
\label{app:Human Rating Design}
To quantitatively assess the perceptual quality of LoRA adaptations, we conducted a human rating study centered on two dimensions: \textit{stability} and \textit{precision}. Six internal raters participated in the study, with each LoRA independently rated by three raters. \textit{Stability} refers to whether the LoRA produces a reliable and uniform visual effect across independently generated images, while \textit{precision} refers to whether the LoRA modifies only the intended target region, leaving all other areas visually faithful to the unmodified reference.

\paragraph{LoRA Selection.}
We sample the rated adapters from the $3{,}965$ LoRAs that remained in Stage-1 expansion through iteration 8 (Fig.~\ref{fig:pipeline-convergence}). We first sample $120$ LoRAs across low, medium, and high levels of stability and precision, so that the rated set covers combinations of consistent and inconsistent, precise and imprecise interventions. We then add $20$ anchors, namely the $10$ highest- and $10$ lowest-scoring adapters, to ensure that both extremes of the quality range are represented. All sampling uses seed $42$, yielding $140$ unique LoRAs. The human ratings are used only to evaluate automatic scores; they are not used as LoCAL supervision, nor for model selection or tuning any LoUPE Score parameter. Because this sampling and the anchors widen the spread of adapter quality relative to the full corpus, the reported correlations apply to this sample rather than to a uniform draw from the corpus.

\paragraph{Rating Presentation.}
For each LoRA, each evaluator was presented with two sets of 20 images: a reference set generated without any LoRA applied, and a target set generated using identical prompts with the LoRA under evaluation. The two sets were displayed in parallel to facilitate direct perceptual comparison. All images were generated under identical sampling conditions.

\paragraph{Rating Procedure.}
Raters scored each LoRA along both dimensions independently from 0 to 5, where 0 denotes the lowest quality, and 5 denotes the highest. For \textit{stability}, raters judged the extent to which the LoRA effect was coherent and uniform across all 20 target images, penalizing cases where the effect was absent in some images or varied erratically in strength. For \textit{precision}, raters judged whether the non-target regions in the target set were faithfully preserved relative to the reference set, penalizing unintended alterations in areas that should remain unchanged. Ratings were made holistically over the full set of 20 image pairs rather than on a per-image basis, encouraging evaluators to form an overall impression of each LoRA's behavior.

\newpage
\section{LoCAL Details}

\subsection{Encoder Architecture}
\label{app:local-encoder-details}

LoCAL combines a bilinear layer representation with learned image and text query adapters to support multimodal LoRA retrieval. Building on the weight canonicalization and Transformer encoding introduced by \citet{han2026w2tloraweightsknow}, we replace rank-level Transformer encoding with paired bilinear measurements that are invariant to equivalent decompositions of the weight update. Canonicalization uses QR decompositions of the LoRA factors followed by a singular value decomposition of their small core matrix, as detailed below. For a LoRA $a$, we suppress the adapter index on its layer-wise quantities and use rank-standardized LoRA pairs
$A_i \in \mathbb{R}^{r' \times d_{\mathrm{in},i}}$ and
$B_i \in \mathbb{R}^{d_{\mathrm{out},i} \times r'}$, where $r'=4$. Here, $A_i$ and $B_i$ are the standardized down and up factors $W'_{\mathrm{down}}$ and $W'_{\mathrm{up}}$ for pair $i$.
The encoder represents the unscaled update $B_iA_i$, without applying the LoRA $\alpha/r$ multiplier or including text-encoder weights.

\paragraph{Spectral decomposition.}
We obtain the singular components of each update without materializing the dense matrix. Thin QR decompositions give $B_i=Q_{B,i}R_{B,i}$ and $A_i^\top=Q_{A,i}R_{A,i}$. We then decompose the small $r'\times r'$ core:
\begin{equation}
  R_{B,i}R_{A,i}^\top = \widetilde U_i\Sigma_i\widetilde V_i^\top,
  \qquad U_i=Q_{B,i}\widetilde U_i,
  \qquad V_i=Q_{A,i}\widetilde V_i.
\end{equation}
Thus, $B_iA_i=U_i\Sigma_iV_i^\top$, with singular values $\sigma_{ik}$ and paired directions $u_{ik},v_{ik}$. The decomposition is computed in float32 without gradients; learning starts at the direction projectors. In practice, the retained SVD components saved during the rank standardization described in Appendix~\ref{app:rank-standardization} can be reused, avoiding a separate decomposition in the encoder.

\paragraph{Bilinear layer representation.}
Instead of a rank-level Transformer, LoCAL combines the singular components through $128$ learned bilinear measurements. Let $\Phi_{d_{\mathrm{out},i}}$ and $\Psi_{d_{\mathrm{in},i}}$ be bias-free linear maps to $\mathbb{R}^{128}$, shared across pairs with the same output or input dimension, respectively. With $s_i=\sum_{k=1}^{r'}\sigma_{ik}$ and $p_{ik}=\sigma_{ik}/s_i$, the layer sketch is
\begin{equation}
  b_i = \operatorname{LN}\!\left(
    \sum_{k=1}^{r'} p_{ik}
    \bigl(\Phi_{d_{\mathrm{out},i}}u_{ik}\bigr)
    \odot \bigl(\Psi_{d_{\mathrm{in},i}}v_{ik}\bigr)
  \right) \in \mathbb{R}^{128}.
\end{equation}
Before layer normalization, this is the diagonal of
$\Phi_{d_{\mathrm{out},i}}(B_iA_i)\Psi_{d_{\mathrm{in},i}}^\top/s_i$.
Consequently, simultaneous sign flips of paired singular vectors cancel, and rotations within repeated-singular-value subspaces leave the sketch unchanged. The representation therefore depends on the weight update rather than its choice of low-rank factors. In the implementation, singular values are clamped below at $10^{-12}$ for numerical stability.

We retain magnitude and spectral shape through four additional statistics:
\begin{equation}
  q_i = \left[
    \log s_i,\quad
    \log s_i-\frac{1}{N}\sum_{j=1}^{N}\log s_j,\quad
    -\frac{\sum_{k=1}^{r'}p_{ik}\log p_{ik}}{\log r'},\quad
    p_{i1}
  \right],
\end{equation}
where $N$ is the number of LoRA pairs and singular values are ordered from largest to smallest. These terms encode total strength, strength relative to the adapter's other layers, normalized spectral entropy, and the leading singular value's share of total strength. Concatenating $b_i$ and $q_i$ gives a $132$-dimensional feature, which is mapped to a layer token:
\begin{equation}
  \operatorname{tok}_i =
  \operatorname{LN}\!\left(\operatorname{GELU}\!\left(
    W_{\mathrm{tok}}[b_i;q_i]+b_{\mathrm{tok}}
  \right)\right) + e_i^{\mathrm{pos}} + e_{\gamma(i)}^{\mathrm{group}}
  \in \mathbb{R}^{256}.
\end{equation}
Here, $e_i^{\mathrm{pos}}$ identifies the pair's position in the fixed layer layout, and $e_{\gamma(i)}^{\mathrm{group}}$ identifies its shape group $\gamma(i)$.

\paragraph{Adapter and query embeddings.}
We prepend a learned CLS token and aggregate the layer tokens with a two-layer, pre-normalized Transformer of width $256$, with eight attention heads, feed-forward width $1{,}024$, GELU activations, and dropout $0.1$. After the final layer normalization, a linear head maps the CLS representation to $z_a\in\mathbb{R}^{512}$, the adapter-indexed form of $z$ in the method section.

On the query side, separate image and text adapters map frozen CLIP features into the shared retrieval space. For modality $m\in\{\mathrm{img},\mathrm{text}\}$ and normalized CLIP feature $\hat c_j=c_j/\lVert c_j\rVert_2$, we use
\begin{equation}
  g^m(c_j)=\operatorname{normalize}\!\left(
    \hat c_j+W_2^m\operatorname{GELU}\!\left(W_1^m\hat c_j\right)
  \right).
\end{equation}
The bias-free down and up projections $W_1^m$ and $W_2^m$ have dimensions $64\times512$ and $512\times64$, respectively. The up projection is initialized to zero, so each query adapter initially preserves the normalized CLIP feature. Following the training objective, we use $\hat z_a=z_a/\lVert z_a\rVert_2$ and $\bar c_j=g^m(c_j)/\lVert g^m(c_j)\rVert_2$ for contrastive similarities and retrieval scores. The query adapter already returns a unit-normalized vector, so the latter normalization leaves its output unchanged.

\subsection{Training Settings}
\label{app:local-training-settings}
Each minibatch contains $48$ LoRAs, with $16$ paired image/text targets sampled per LoRA. The learned temperature $\tau$ is initialized at $0.07$. We use AdamW with peak learning rate $2.5\times10^{-4}$, weight decay $6.609\times10^{-6}$, OneCycleLR scheduling, mixed precision, and gradient clipping at $1.0$.

\subsection{Variation across Candidate Subsets}
\label{app:retrieval-subset-variation}

Table~\ref{tab:retrieval-subset-variation} reports the means and standard deviations behind the $125$- and $627$-candidate pools in Table~\ref{tab:main_retrieval}. Each pool is resampled from the $1{,}254$ test LoRAs with five seeds, and queries are restricted to the sampled adapters. The full pool contains every test LoRA and therefore has a single result.

\begin{table}[htbp]
  \centering
  \small
  \caption{Retrieval results over five candidate subsets, reported as mean $\pm$ standard deviation. Recall is reported in percent.}
  \label{tab:retrieval-subset-variation}
  \begin{tabular}{llcccc}
    \toprule
    \# LoRAs & Method & R@1 & R@5 & R@10 & MRR \\
    \midrule
    \multicolumn{6}{c}{Image-to-LoRA} \\
    \midrule
    \multirow{5}{*}{125} & Stylus & $10.94 \pm 1.92$ & $21.15 \pm 1.63$ & $27.63 \pm 2.10$ & $0.1548 \pm 0.0158$ \\
     & Stylus+ & $13.65 \pm 3.22$ & $26.45 \pm 1.69$ & $34.27 \pm 1.07$ & $0.1932 \pm 0.0252$ \\
     & LoCAL & $19.61 \pm 1.71$ & $42.92 \pm 2.04$ & $56.32 \pm 1.71$ & $0.3142 \pm 0.0171$ \\
     & Stylus++ & $26.09 \pm 3.58$ & $45.36 \pm 4.42$ & $55.12 \pm 4.19$ & $0.3437 \pm 0.0390$ \\
     & Oracle & $54.95 \pm 2.40$ & $74.56 \pm 1.78$ & $82.61 \pm 1.33$ & $0.6419 \pm 0.0212$ \\
    \cmidrule(lr){1-6}
    \multirow{5}{*}{627} & Stylus & $5.86 \pm 0.30$ & $11.91 \pm 0.28$ & $15.42 \pm 0.33$ & $0.0850 \pm 0.0030$ \\
     & Stylus+ & $7.14 \pm 0.38$ & $14.97 \pm 0.74$ & $19.32 \pm 0.74$ & $0.1054 \pm 0.0050$ \\
     & LoCAL & $8.84 \pm 0.28$ & $22.22 \pm 0.60$ & $30.46 \pm 0.72$ & $0.1623 \pm 0.0041$ \\
     & Stylus++ & $15.16 \pm 0.51$ & $29.25 \pm 0.91$ & $36.10 \pm 1.04$ & $0.2124 \pm 0.0060$ \\
     & Oracle & $41.55 \pm 0.50$ & $58.06 \pm 0.61$ & $65.05 \pm 0.63$ & $0.4969 \pm 0.0053$ \\
    \midrule
    \multicolumn{6}{c}{Text-to-LoRA} \\
    \midrule
    \multirow{6}{*}{125} & Stylus & $14.36 \pm 1.38$ & $25.17 \pm 2.77$ & $32.32 \pm 2.97$ & $0.1920 \pm 0.0188$ \\
     & Stylus+ & $17.05 \pm 2.28$ & $30.76 \pm 3.42$ & $38.89 \pm 3.30$ & $0.2305 \pm 0.0266$ \\
     & LoCAL & $15.35 \pm 1.43$ & $37.57 \pm 1.46$ & $51.56 \pm 1.48$ & $0.2693 \pm 0.0136$ \\
     & CARLoS (2 seeds) & $27.36 \pm 1.33$ & $47.68 \pm 2.11$ & $57.17 \pm 2.59$ & $0.3752 \pm 0.0154$ \\
     & Stylus++ & $29.81 \pm 3.59$ & $50.25 \pm 4.48$ & $59.64 \pm 4.83$ & $0.3863 \pm 0.0401$ \\
     & Oracle & $72.91 \pm 0.98$ & $87.19 \pm 0.77$ & $91.72 \pm 0.61$ & $0.7941 \pm 0.0086$ \\
    \cmidrule(lr){1-6}
    \multirow{6}{*}{627} & Stylus & $8.53 \pm 0.47$ & $15.78 \pm 0.61$ & $19.84 \pm 0.78$ & $0.1168 \pm 0.0050$ \\
     & Stylus+ & $10.23 \pm 0.72$ & $19.09 \pm 1.07$ & $23.92 \pm 1.11$ & $0.1407 \pm 0.0086$ \\
     & LoCAL & $6.09 \pm 0.16$ & $16.90 \pm 0.31$ & $24.59 \pm 0.31$ & $0.1250 \pm 0.0023$ \\
     & CARLoS (2 seeds) & $15.81 \pm 0.29$ & $30.60 \pm 0.50$ & $37.84 \pm 0.59$ & $0.2338 \pm 0.0035$ \\
     & Stylus++ & $18.71 \pm 1.16$ & $33.94 \pm 0.65$ & $41.35 \pm 0.78$ & $0.2526 \pm 0.0095$ \\
     & Oracle & $60.65 \pm 0.42$ & $76.07 \pm 0.60$ & $81.35 \pm 0.51$ & $0.6789 \pm 0.0046$ \\
    \bottomrule
  \end{tabular}
\end{table}

\subsection{Retrieval under Swapped Inputs}
\label{app:retrieval-input-swaps}

We test dependence on candidate information by swapping retrieval inputs between dissimilar LoRAs while keeping weights, candidate IDs, queries, and relevance labels fixed. From the $1{,}254$ test LoRA versions, we select 137 nonoverlapping pairs whose cosine similarities lie in the bottom $10\%$ for both metadata text (title, description, and trigger words) and example-image representations. Shuffled greedy matching uses seed 42, without diagnostic queries or retrieval outcomes in pair selection. All queries target these 274 LoRAs and are ranked against the same 274 candidates.

Stylus uses titles and descriptions, and Stylus+ adds tags. For Stylus++, the retrieval document contains the title, tags, and a GPT summary combining text fields (title, description, tags, and trigger words) with uploader-provided gallery images and paired prompts. Partial swaps exchange either the text fields or the gallery images and paired prompts, retaining the other source and regenerating summaries with the same GPT instruction. Text-field swaps also replace the retrieval title and tags. Full swaps exchange all retrieval inputs, including existing summaries, without regeneration.

Stylus variants use $19{,}152$ text queries, while LoCAL uses $19{,}144$ unique-text groups. All methods use the same $57{,}456$ image queries. Metrics average queries within each LoRA, then LoRAs equally. Table~\ref{tab:retrieval-input-swaps} reports recall as percentages and MRR@10, which assigns zero reciprocal rank when the target falls outside the top ten. This differs from the full MRR in Table~\ref{tab:main_retrieval}. The text-query grouping difference should also be kept in mind when comparing methods. LoCAL uses weights alone, so its results apply to every swap condition.

\begin{table}[htbp]
  \centering
  \small
  \setlength{\tabcolsep}{4.5pt}
  \caption{Retrieval under controlled input swaps with 274 candidates. Gallery swaps exchange images and their paired prompts together. Recall is reported in percent. LoCAL's candidate inputs and results are unchanged across conditions.}
  \label{tab:retrieval-input-swaps}
  \begin{tabular}{llcccccccc}
    \toprule
    & & \multicolumn{4}{c}{\textbf{Text-to-LoRA}} & \multicolumn{4}{c}{\textbf{Image-to-LoRA}} \\
    \cmidrule(lr){3-6} \cmidrule(lr){7-10}
    Method & Condition & R@1 & R@5 & R@10 & MRR@10 & R@1 & R@5 & R@10 & MRR@10 \\
    \midrule
    Stylus & Original & 16.84 & 28.87 & 34.35 & 0.2197 & 12.04 & 21.96 & 27.51 & 0.1641 \\
    Stylus & All swapped & 0.09 & 0.52 & 1.33 & 0.0033 & 0.08 & 0.72 & 1.83 & 0.0043 \\
    Stylus+ & Original & 19.41 & 34.31 & 41.95 & 0.2587 & 15.10 & 29.00 & 35.62 & 0.2113 \\
    Stylus+ & All swapped & 0.06 & 0.42 & 0.99 & 0.0024 & 0.09 & 0.54 & 1.36 & 0.0032 \\
    Stylus++ & Original & 33.03 & 53.30 & 61.39 & 0.4180 & 28.29 & 47.88 & 56.24 & 0.3679 \\
    Stylus++ & Text swapped & 31.32 & 49.10 & 56.54 & 0.3903 & 26.45 & 44.05 & 52.23 & 0.3410 \\
    Stylus++ & Gallery swapped & 1.35 & 3.95 & 5.72 & 0.0259 & 1.03 & 4.13 & 6.20 & 0.0245 \\
    Stylus++ & All swapped & 0.06 & 0.48 & 1.04 & 0.0026 & 0.07 & 0.38 & 0.93 & 0.0023 \\
    LoCAL & Weights only & 11.07 & 27.43 & 39.03 & 0.1839 & 14.43 & 33.58 & 45.21 & 0.2274 \\
    \bottomrule
  \end{tabular}
\end{table}

Swapping gallery images and paired prompts reduces Stylus++ Recall@1 sharply in both modalities, whereas retaining those examples preserves most of its performance under text-field swaps. These controlled strong mismatches demonstrate dependence on aligned examples.

\subsection{Weight-Encoder Ablation}
\label{app:weight-encoder-ablation}

We replace LoCAL's weight encoder with the GL-equivariant architecture of Learning on LoRAs~\citep{putterman2025learningonloras}, retaining the same SD1.5 collection, behavioral supervision, and contrastive retrieval objective. Both encoders retrieve from text and image queries over the same $1{,}254$ held-out test LoRAs. Table~\ref{tab:weight-encoder-ablation} reports Recall@K and full MRR averaged across LoRAs, following the aggregation in Table~\ref{tab:main_retrieval}. This compares weight encoders within LoCAL's retrieval framework.

\begin{table}[htbp]
  \centering
  \small
  \caption{Weight-encoder ablation with $1{,}254$ held-out candidates. Both encoders use the same behavioral supervision and contrastive retrieval objective. Recall is reported in percent.}
  \label{tab:weight-encoder-ablation}
  \begin{tabular}{llcccc}
    \toprule
    Query & Weight encoder & R@1 & R@5 & R@10 & MRR \\
    \midrule
    Text & GL-equivariant & 1.25 & 4.42 & 7.33 & 0.0368 \\
    Text & LoCAL & 4.07 & 11.90 & 17.49 & 0.0885 \\
    \midrule
    Image & GL-equivariant & 3.05 & 9.39 & 14.11 & 0.0701 \\
    Image & LoCAL & 6.03 & 16.21 & 22.92 & 0.1184 \\
    \bottomrule
  \end{tabular}
\end{table}

LoCAL achieves higher recall and MRR for both query modalities. These results show that encoder choice affects retrieval under the shared supervision and objective.

\end{document}